%% file: main_arxiv.tex
\pdfoutput=1
\documentclass[10pt,twocolumn,letterpaper]{article}
\usepackage[pagenumbers]{cvpr}
\makeatletter
\patchcmd{\@maketitle}{\vskip .375in}{\vspace*{-30pt}}{}{\PackageError{main_arxiv}{Title patch failed}{}}
\patchcmd{\@maketitle}{\vspace*{12pt}}{\vspace*{2pt}}{}{\PackageError{main_arxiv}{Title patch failed}{}}
\patchcmd{\@maketitle}{\vspace*{24pt}}{\vspace*{12pt}}{}{\PackageError{main_arxiv}{Title patch failed}{}}
\makeatother
\input{preamble}

\definecolor{cvprblue}{rgb}{0.21,0.49,0.74}
\usepackage[pagebackref,breaklinks,colorlinks,allcolors=cvprblue]{hyperref}

\def\confName{CVPR}
\def\confYear{2027}
\title{Procedural VFX Generation with AI Agents}
\author{%
Yuekun Dai$^{1,*}$\quad
Weifeng Chen$^{2}$\quad
Yijun Li$^{2}$\quad
Xinyu Gong$^{2}$\\
Dong Liu$^{2}$\quad
Shangchen Zhou$^{1}$\quad
Chen Change Loy$^{1}$\\[0.4em]
{\normalsize $^{1}$S-Lab, Nanyang Technological University\qquad
$^{2}$Adobe}\\[0.2em]
{\normalsize\url{https://ykdai.github.io/projects/VFXGen}}%
}
\hypersetup{
  pdftitle={Procedural VFX Generation with AI Agents},
  pdfauthor={Yuekun Dai, Weifeng Chen, Yijun Li, Xinyu Gong, Dong Liu, Shangchen Zhou, Chen Change Loy}
}

\begin{document}
\twocolumn[{%
\renewcommand{\twocolumn}[1][]{#1}%
\maketitle

\begin{minipage}{\textwidth}
\centering
\includegraphics[width=\linewidth]{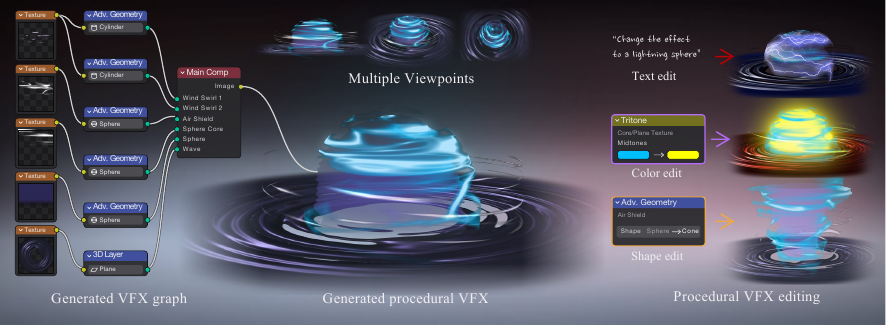}
\captionsetup{skip=4pt}
\captionof{figure}{VFXGen generates a VFX asset as an editable After Effects project rather than a video. The project is a parametric graph of 3D components such as shapes, sprites, emitters, and textures, composited as layers. Unlike generated video, it keeps this layered 3D structure, so it can be viewed from any angle, retimed, and reused, and it can be edited without regeneration, either through a text instruction or by adjusting its parameters directly, as in the recoloring and reshaping shown.}
\label{fig:teaser}
\end{minipage}
\vspace{0.3\baselineskip}
}]

\begingroup
\renewcommand{\thefootnote}{\fnsymbol{footnote}}
\footnotetext[1]{Work done during internship at Adobe.}
\endgroup

\input{sec/0_abstract}

\input{sec/1_introduction}

\input{sec/3_related_work}

\input{sec/4_method}

\input{sec/5_data_collection}

\input{sec/6_experiments}

\input{sec/7_limitation}

\input{sec/8_conclusion}

{
\small
\bibliographystyle{ieeenat_fullname}
\bibliography{main}
}

\clearpage
\appendix
\input{sec/X_suppl}

\end{document}

%% file: preamble.tex
\usepackage[T1]{fontenc}
\input{math_commands}

\usepackage{multirow}
\graphicspath{{figs/}}

%% file: math_commands.tex
\usepackage{amsmath,amsfonts,bm}

\def\eqref#1{equation~\ref{#1}}

\def\1{\bm{1}}

\DeclareMathAlphabet{\mathsfit}{\encodingdefault}{\sfdefault}{m}{sl}
\SetMathAlphabet{\mathsfit}{bold}{\encodingdefault}{\sfdefault}{bx}{n}

%% file: sec/0_abstract.tex
\begin{abstract}

Professional visual effects (VFX) are authored as layered, procedural projects whose components, parameters, and timelines remain editable.
Existing generative approaches instead synthesize flattened videos, limiting fine-grained control, reuse, and integration into authoring workflows.
We introduce VFXGen, an agentic framework that generates editable 2D and 3D VFX directly as executable Adobe After Effects projects.
VFXGen exposes projects through a structured JSON representation and decomposes generation into two stages: a Planner converts a text prompt and reference image into a compositional plan, and an Executor realizes the plan as operations and parameters that reconstruct a valid project.
With the same base model, this structured-file interface reduces token consumption by about 90\% and project complexity by 70 to 84\% compared with GUI- or MCP-based interaction.
Since high-quality artist-authored After Effects projects are scarce, we further introduce a hybrid training strategy that learns temporal and spatial structure from Unreal Engine assets, VFX composition from online tutorials, and executable operations and parameters from After Effects projects.
We also establish, to our knowledge, the first benchmark for procedural VFX generation, comprising 120 film-compositing and 80 game-style cases, each pairing a text prompt with a reference image.
After fine-tuning, VFXGen achieves the highest video-quality score among the compared agents and a 47.8\% top-1 user preference, matching or surpassing strong general-purpose coding agents while retaining full editability.
These results establish structured project generation as a practical alternative to flattened VFX synthesis.

\end{abstract}

%% file: sec/1_introduction.tex
\section{Introduction}
\label{sec:intro}

\input{sec/fig_production}

Visual effects (VFX) are central to modern film and game production, enabling phenomena such as fire, smoke, explosions, and magic spells.
In professional workflows, however, a VFX asset is not authored merely as a sequence of pixels.
It is constructed as a procedural asset comprising editable components, such as shapes, sprites, emitters, and textures, together with the parameters and keyframes controlling their appearance, motion, and timing.
As illustrated in Figs.~\ref{fig:teaser} and \ref{fig:production}, a complete VFX asset is progressively decomposed into semantic components, reusable building blocks, layers, and their underlying parameters.
This structured representation allows artists to modify, retime, and reuse a VFX asset without rebuilding it.

Recent generative models~\cite{vfxcreator2025,omnieffects2025,vfxmaster2025,refvfx2026,effectmaker2026} can synthesize compelling VFX clips from text prompts or reference images.
Nevertheless, their outputs are typically flattened videos.
Even when an alpha channel is provided~\cite{transpixeler2025,shiftable2025,wanalphapp2026,transanimate2025,unirgba2026}, the underlying components, parameters, and timelines are unavailable for fine-grained editing.
Rendered clips also lack the spatial structure required to inspect or adjust a 3D VFX asset from different viewpoints.
Professional authoring therefore requires generating the procedural asset itself, not only its rendered appearance.

General-purpose coding agents~\cite{yang2024sweagent,hong2024cogagent,psbench2026,cutverse2026} offer a potential route to automating this process by operating professional VFX software.
In practice, \textit{three challenges} limit their effectiveness.
First, these agents lack reliable knowledge of the semantics and interactions of the many effects, parameters, and options exposed by VFX software.
Second, they lack the compositional and temporal priors needed to decompose a reference into suitable components and coordinate their appearance, motion, and timing.
Third, constructing a VFX asset through long sequences of GUI or API operations is inefficient, token-intensive, and prone to execution errors.
Consequently, directly applying general-purpose agents often produces visually crude VFX or unnecessarily complex projects.

We introduce VFXGen, an agentic framework that generates editable 2D and 3D VFX directly as executable After Effects projects.
Given a text prompt and a reference image, VFXGen constructs a layered project containing the components, parameters, keyframes, and alpha transparency needed to reproduce the target VFX.
As shown in Fig.~\ref{fig:teaser}, each generated VFX asset is represented as a parametric graph of 3D components, such as shapes, sprites, emitters, and textures, that can be freely adjusted, retimed, reused, or revised by a text instruction, all without regeneration.
We use After Effects as a unified authoring environment because it supports both 2D compositing and spatially arranged 3D components, and because it ships with emitters, shapes, and a full set of noise and texture generators, so an entire VFX asset can be built in one tool, whereas Unity and Unreal rely on externally authored textures.

\begin{figure*}[t]
\centering
\includegraphics[width=1.0\linewidth]{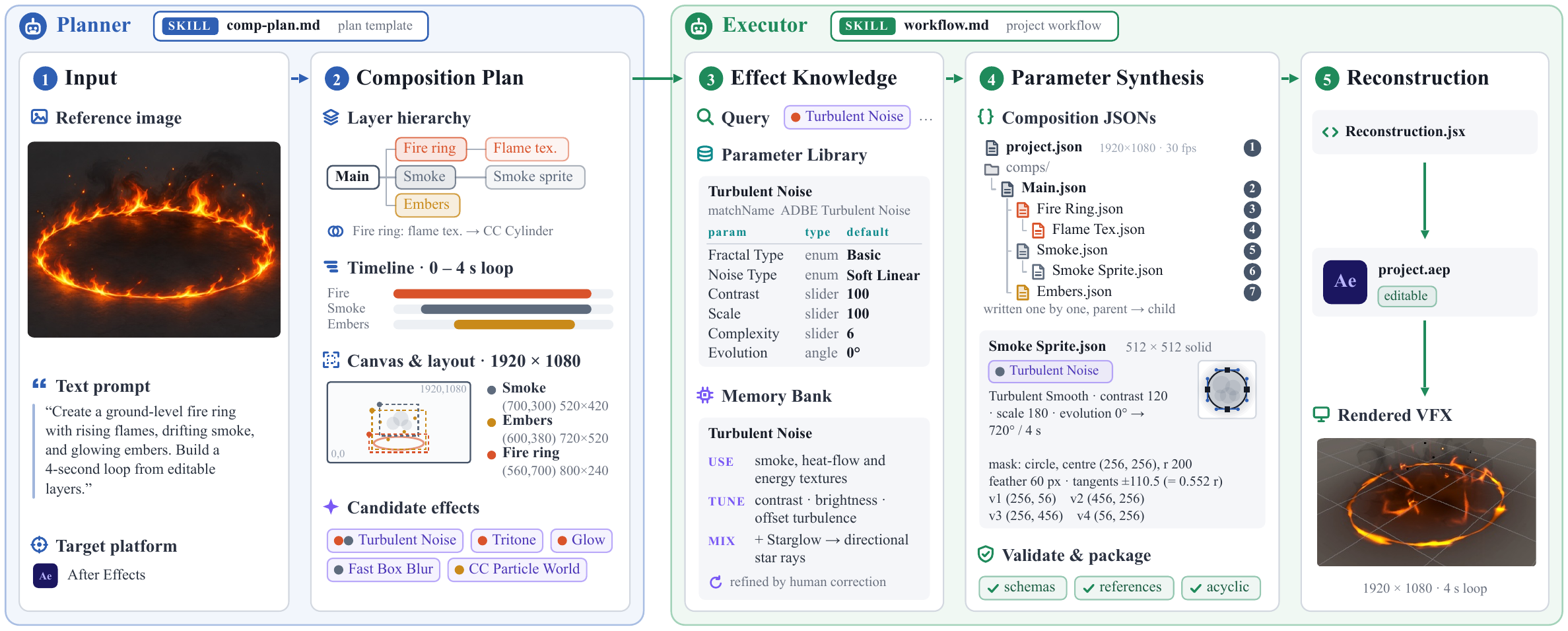}
\vspace{-6mm}
\caption{Our pipeline for a ground-level fire ring. In steps 1 and 2, the Planner turns the reference image, prompt, and target platform into a composition plan specifying the layer hierarchy, timeline, compositing method, layout, and candidate effects without parameter values. In steps 3 to 5, the Executor retrieves effect knowledge, synthesizes and validates one JSON per composition from parent to child, and a script rebuilds an editable After Effects project. Each agent follows its own skill file.}
\label{fig:pipeline}
\vspace{-2mm}
\end{figure*}

VFXGen addresses the three challenges with three components.
To provide reliable software knowledge, it retrieves the semantics and interactions of effect parameters from an effect parameter library and a memory bank.
To provide composition and timing priors, we train a domain-specific Planner that decomposes the target appearance into a composition plan.
To avoid step-by-step interaction, we introduce a bidirectional representation that exposes After Effects projects as JSON and converts the generated JSON back into an executable project.
The agent can therefore author and revise the project at the file level instead of issuing a long sequence of GUI or API actions.

VFXGen separates generation into a Planner and an Executor.
The Planner converts the text prompt and reference image into a structured composition plan, while the Executor translates it into concrete After Effects operations and parameters.
This separation keeps high-level composition distinct from software-specific execution and allows each stage to exploit the most suitable supervision.
Unreal Engine assets and online tutorials provide abundant examples of VFX composition and temporal structure, but lack executable After Effects operations.
Artist-authored After Effects projects provide such grounding but are comparatively scarce.
We therefore train the Planner to learn composition and timing from all three sources, while the Executor learns to realize these plans as valid After Effects projects.
Both are initialized from the same Qwen3.8-27B backbone.

For evaluation, we construct, to our knowledge, the first benchmark for procedural VFX generation.
It contains 120 film-compositing and 80 game-style cases, each with a text prompt and reference image.
With the same base model, file-level generation cuts API-weighted token consumption by about 90\% and project complexity from 5.2k--9.7k to 1.6k estimated manual operations compared with GUI or MCP interaction.
After task-specific training, VFXGen achieves the highest DOVER video-quality score and 47.8\% top-1 user preference against Claude Opus 5, GPT 6 Astra, and the untuned backbone, while producing valid projects whose components and parameters stay editable.

Our contributions are threefold:
i) We formulate procedural VFX generation as the synthesis of editable, executable project files and introduce a benchmark containing 200 film and game-style cases.
ii) We propose VFXGen, a structured Planner-Executor framework that combines effect knowledge retrieval with a bidirectional After Effects-JSON representation, enabling efficient file-level generation of editable 2D and 3D VFX.
iii) We develop a hybrid training strategy that learns composition and timing from Unreal Engine assets and online tutorials while grounding execution in artist-authored After Effects projects. Experiments show that the structured interface improves efficiency and project simplicity, while task-specific training improves visual quality and user preference.

%% file: sec/fig_production.tex
\begin{figure*}[t]
\centering
\vspace{-3mm}
\includegraphics[width=0.95\linewidth]{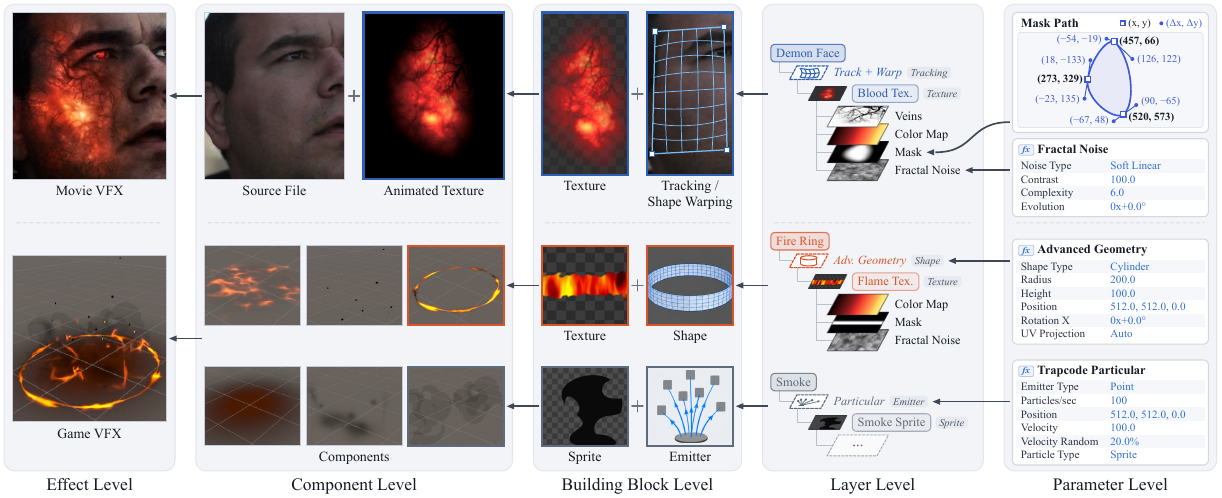}
\vspace{-4mm}
\caption{Movie VFX above and game VFX below. The \emph{effect level} is the complete asset, decomposed at the \emph{component level} into components of textures, shapes, sprites, and emitters at the \emph{building block level}. At the \emph{layer level}, AE compositions contain building-block layers; textures comprise noise, color-map, and mask layers nested under their consuming layers. At the \emph{parameter level}, parameters and keyframes drive layers and effects.}
\label{fig:production}
\vspace{-5mm}
\end{figure*}

%% file: sec/3_related_work.tex
\vspace{-2mm}
\section{Related Work}
\label{sec:related}

\noindent \textbf{VFX Video Generation.}
Generative models have been applied to visual effects along two routes.
The first synthesizes the VFX directly on the target content, taking a text prompt and an image or video of the subject and rendering the finished shot, with the VFX specified by a category label or a reference clip~\citep{vfxcreator2025,omnieffects2025,vfxmaster2025,refvfx2026,effectmaker2026}.
The second follows the compositing workflow of film production, generating the VFX as a standalone element with an alpha channel~\citep{transpixeler2025,shiftable2025,wanalphapp2026,transanimate2025,unirgba2026} or as separate foreground and background layers~\citep{layerflow2025,layert2v2025}, to be composited onto footage in post-production software.
Both routes yield compelling previews, but the asset they deliver is a clip.
Clips of either kind have no components, parameters, or timeline to adjust, and their resolution and length are fixed by the video backbone.
Users therefore cannot adjust, for example, the exact RGB value of a flame or the curve of its intensity over time.
Our method instead outputs a project, where every such parameter stays exposed and editable without regeneration.

\noindent \textbf{Procedural Material Generation.}
Our emphasis on structured, parametric output connects to procedural material generation.
A procedural material is a node graph, as authored in Substance Designer or Blender, whose nodes are image operators and whose edges route their outputs, so the task is to generate the graph rather than a rendered image.
MatFormer~\citep{matformer2022} trains a multi-stage transformer from scratch on a few thousand graphs, generating first the nodes, then their parameters, and finally the edges, while enforcing graph validity, but it samples graphs unconditionally and accepts neither text nor images.
Hu et al.~\citep{hu2023procmat} add a CLIP encoder so that the transformer can be conditioned on a text or image prompt.
Li et al.~\citep{procmatrl2024} train the parameter prediction with reinforcement learning, using the appearance similarity between the rendered material and the target image as the reward.
Moving to pretrained foundation models, VLMaterial~\citep{vlmaterial2025} converts graphs into Python programs and fine-tunes a pretrained vision-language model to write them from an image, and MultiMat~\citep{multimat2026} feeds a multimodal model both the program and renders of its intermediate nodes, with a constrained tree search that keeps the program valid.
However, a procedural material is a shader.
It describes the surface of a given geometry, carries no 3D structure of its own, and does not move.
Our method generates the VFX itself, whose components have 3D shape, animate over a timeline, and composite into a shot.

\noindent \textbf{Tool-Using Multimodal Agents.}
Tool-using agents let a language model act by calling tools between reasoning steps~\citep{yao2023react,schick2023toolformer}.
Their reliability depends less on the model than on the interface it is given, as SWE-agent shows for codebases~\citep{yang2024sweagent} and CogAgent for GUI screenshots~\citep{hong2024cogagent}.
Such agents have been applied to creative software, writing Blender code to build or edit 3D scenes~\citep{scenecraft2024,threedgpt2025,blenderalchemy2024,blendergym2025,simworlds2026}, driving game engines through tool calls~\citep{cutsceneagent2026,autoue2026}, operating Photoshop and post-production tools through GUIs or MCP, where success rates remain low~\citep{psbench2026,cutverse2026,osexpert2026,hybridguimcp2026}, retouching photos by planning Lightroom or procedural adjustments~\citep{monetgpt2025,photoartagent2025,jarvisart2025,photoagent2026}, and generating motion graphics as animation code or Lottie files~\citep{keyframer2024,logomotion2025,mggen2025,mover2025,lottiegpt2026}.
Closest to VFX, KinemaFX~\citep{kinemafx2025} retrieves and recombines existing particle effects, Elemental Alchemist~\citep{elementalalchemist2026} is an interface for semantically editing particle systems, and ParticleGen~\citep{particlegen2026} synthesizes a Niagara particle system from a prompt with a multi-agent loop.
These works rely on retrieved assets or an interactive interface, or cover particle systems alone, and none generates a complete VFX project end to end.
Our skills expose After Effects projects to the agent as a verifiable representation, and our trained Planner and Executor generate the full project, with its components, effects, parameters, and timing, from a prompt and a reference image.

%% file: sec/4_method.tex
\vspace{-2mm}
\section{Methodology}
\label{sec:method}

\noindent \textbf{Procedural VFX Representation.}
As illustrated in Fig.~\ref{fig:production}, a VFX asset is organized across five conceptual levels, namely effect, component, building block, layer, and parameter.
The root, the effect level, is the complete VFX asset, which is decomposed into semantic components constructed from reusable building blocks such as textures, shapes, sprites, and emitters.
These building blocks are instantiated as After Effects compositions and layers, whose appearance, motion, and timing are controlled by parameters and keyframes.
In the executable project, a composition stacks several layers, and a composition may itself be used as a layer inside another, so the hierarchy becomes a directed acyclic graph (DAG) of compositions.
Each layer in turn carries a stack of \emph{effects}, the parametric operations After Effects applies to it, such as Fractal Noise to generate a texture, CC Cylinder to wrap it onto a shape, or Particular to emit sprites, each exposing its own parameters and keyframes.
We use \emph{effect} only in this sense, and call the complete visual effect that the project produces a VFX asset.
This representation supports both film VFX and game-style 3D VFX in After Effects.
Unlike flattened videos, it preserves the structure required for editing, retiming, and reuse, while providing a common output space for the Planner and Executor.
A visualized example is in the supplementary material.

\noindent \textbf{Task Definition.}
We formalize procedural VFX generation as follows: given a text prompt, a reference image, and optionally source footage, the system produces a complete After Effects \texttt{.aep} project file that realizes the described VFX and renders the final composited output.
We export every composition of the project DAG as its own composition JSON and maintain a single \texttt{project.json} that records the graph together with the project-level settings.
We implement paired deconstruction and reconstruction procedures that export a project to JSON and rebuild it into a valid project.
Deconstruction records every layer of every composition, including light, shape, and camera layers, with its basic properties and the full parameters of every effect, so that the complete structure survives round-trip conversion.
A \emph{workflow skill} documents this format for the agent, which reads it before every generation.
Generating a project therefore means writing \texttt{project.json} and one JSON file per composition.
As shown in Fig.~\ref{fig:pipeline}, we generate them with a two-stage pipeline, defined by two skill files that the Planner and Executor read before acting.
The Planner decides which components to build and how to arrange and animate them, while the Executor decides how to realize them with After Effects operations and parameters.

\noindent \textbf{Planner.}
The Planner predicts a composition plan with five parts.
The \emph{layers and composition hierarchy} names the components the VFX decomposes into and, under each, the building blocks that realize it, nested as compositions used as layers of one another.
The \emph{timeline and animation} places every component on a shared clock, fixing when it appears, how long it lasts, and when it fades, so that components can be staggered.
The \emph{compositing method} states how the components combine, such as which texture is warped onto which shape and how the resulting layers blend.
The \emph{layout, canvas, and bounding boxes} fix the output resolution and a 2D or 3D bounding box per layer, which places each component in space.
Finally, the \emph{candidate effects} name which effects to apply on each layer and what to use each for.

\noindent \textbf{Executor.}
The Executor looks each candidate effect up in the \emph{effect parameter library} and the \emph{memory bank}, described below, to obtain its calling convention.
With these conventions in hand, it writes the JSON files one composition at a time, filling in the effects on each layer and their parameter values against the bounding boxes, the per-component timing, and the hierarchy the Planner fixed.

\noindent \textbf{Effect Parameter Library and Memory Bank.}
Knowing the JSON format is not enough to write a valid project.
The agent also has to know which parameters each effect accepts and what they do.
The effect parameter library provides each effect's schema, parameter types, ranges, and admissible values, which guarantee syntactic validity.
The memory bank provides semantic guidance, common effect combinations, and non-obvious parameter behaviors.
We build the library with a script run inside After Effects that exports the full parameter inventory of every effect.
Each entry records a parameter's type, its enumerated options, its default value, and the range it admits.
This grounds the agent in each effect's admissible parameter space, so out-of-range values and undefined parameter names are rejected before a project is built.
A schema says nothing about what an effect is for, so we also create a memory entry for each effect.
It records which types of VFX assets the effect helps create, which other effects it is usually paired with, and non-obvious parameter behaviors, such as the default emission direction of an emitter or whether a rotation parameter turns clockwise or counterclockwise.
To write these entries, we had Claude Code review our training projects with their renders and note what stood out for each effect, and then corrected them by hand.
At inference, both are read-only.

\noindent \textbf{Validation and Reconstruction.}
The packaged result is validated: every parameter against its effect's schema, every cross-reference and layer index against what exists, every asset file for presence, and the composition dependencies for acyclicity.
A JavaScript script then rebuilds the validated JSON into a \texttt{.aep} project and renders the final VFX.

\noindent \textbf{Training the Two Agents.}
We split the pipeline into a Planner and an Executor because of data scarcity.
The composition plan is tool-agnostic, so all three data sources supervise the Planner, while After Effects projects provide the only executable supervision for the Executor.
The two are LoRA~\citep{hu2022lora} adapters over the Qwen3.8-27B~\citep{qwen38} backbone, each fine-tuned on its corresponding data.

%% file: sec/5_data_collection.tex
\vspace{-2mm}
\section{Data Collection and Processing}
\label{sec:data}

Training the two agents requires editable project files, but, to our knowledge, no public dataset provides After Effects projects for procedural VFX generation.
Publicly available After Effects (AE) projects are scarce, and those we can collect often lack onset and dissipation animation, contain many compositions with no clear role, and cover few VFX types.
We therefore build our dataset from the three sources summarized in Table~\ref{tab:data_sources}, namely AE projects, Unreal Engine VFX assets, and online VFX tutorials.
All three sources supervise the Planner, while the AE projects provide the only executable supervision for the Executor.

\begin{table}[t]
\centering
\caption{Training data sources, their count after cleaning, the supervision extracted from each, and the agent it supervises.}
\vspace{-1mm}
\label{tab:data_sources}
\small
\setlength{\tabcolsep}{3pt}
\resizebox{\linewidth}{!}{
\begin{tabular}{lrll}
\toprule
{\bf Source} & {\bf Count} & {\bf Extracted supervision} & {\bf Agent} \\
\midrule
After Effects projects      & 1158 & full plan, operations, parameters       & Planner, Executor \\
Unreal Engine VFX assets    & 1128 & timeline, layout, compositing method   & Planner \\
Online VFX tutorials        & 4030 & compositing method, candidate effects & Planner \\
\bottomrule
\end{tabular}}
\vspace{-3mm}
\end{table}

\noindent \textbf{After Effects Projects.}
Our AE projects are of two kinds, single components and complete VFX assets.
We select 200 single-component parametric textures across preset categories and 325 emitter animations from Trapcode Particular's 548 presets, as detailed in the supplementary material.
We further hand-make 80 shape animations of different types and draw 127 sprite animations with AE masks.
The second kind consists of 426 artist-made VFX assets, semantically complete and more complex, collected from publicly shared files and purchases.
In total, this gives 1158 AE projects.
As delivered, an artist project contains more than 20 compositions that follow the artist's working habits rather than the structure of the VFX.
We manually clean each project into 7 to 8 compositions representing shapes, sprites, emitters, or textures in Fig.~\ref{fig:production}. Our AE plugin, \emph{Advanced Geometry}, wraps textures onto 3D shapes to preserve three-dimensional components. The supplementary material details the cleaning procedure and plugin.
This uniform structure makes the projects easy to augment: we recombine parts, giving a shape a different texture or an emitter a different sprite, and resample rotation, scale, and radius.
We then annotate each project with an agent, rendering every composition on its own and describing it together with the effects that produced it; these descriptions form the project's composition plan, from which the Executor learns to write each composition's JSON, as it does at inference.
To check these annotations, we built an HTML review page that shows each rendered composition next to its description.
We manually screened every description and corrected the wrong ones.

\noindent \textbf{Unreal Engine VFX Assets.}
To supply the timeline dynamics and spatial structure that most AE files lack, we collect VFX assets from Unreal Engine, which provides many fully animated VFX assets and whose Niagara system supports standardized batch extraction.
From every part of a VFX asset we extract its keyframe times, spatial extent, and how it combines with the other parts.
These assets contain no AE operation, but they constrain a plan's timeline, layout, and compositing method just as an AE project would.

\noindent \textbf{Online VFX Tutorials.}
To broaden coverage, we use 4030 AE tutorial videos from YouTube and Bilibili in Chinese, English, Japanese, and Korean, which explain how a VFX asset is composited and which effects it uses.
We transcribe the narration with Whisper~\citep{radford2023whisper}, take the frame that best matches the target VFX as the reference image, and use the Claude Code agent to extract from the transcript the compositing method and candidate effects of a plan.

%% file: sec/6_experiments.tex
\vspace{-2mm}
\section{Experiments}
\label{sec:experiments}

\begin{table*}[t]
\centering
\caption{Three pipelines for generating After Effects projects on 20 cases, all driven by GPT 6 Astra without fine-tuning; per-case means. Token usage in millions; API-weighted tokens use the pricing ratios in the text. MEMO in thousands.}
\vspace{-3mm}
\label{tab:agent_efficiency}
\small
\setlength{\tabcolsep}{5pt}
\renewcommand{\arraystretch}{1.0}
\resizebox{0.8\linewidth}{!}{
\begin{tabular}{@{}lcccccc@{}}
\toprule
\multirow{2}{*}{\textbf{Pipeline}} &
\multirow{2}{*}{\textbf{Time (min)} $\downarrow$} &
\multirow{2}{*}{\textbf{MEMO (k)} $\downarrow$} &
\multicolumn{4}{c}{\textbf{Token usage (M)} $\downarrow$} \\
\cmidrule(lr){4-7}
 & & & Uncached input & Cached input & Output & API-weighted \\
\midrule
Computer Use (GUI) & 15.3 & 9.74 & 0.34 & 17.17 & 0.01 & 2.11 \\
Codex + Higgsfield MCP & 17.4 & 5.24 & 0.03 & 11.87 & 0.02 & 1.33 \\
\midrule
\textbf{Codex + our skills (Ours)} & 4.8 & 1.58 & 0.07 & 0.44 & 0.01 & 0.14 \\
\bottomrule
\end{tabular}}
\vspace{-2mm}
\end{table*}

\begin{figure}[t]
\centering
\includegraphics[width=\linewidth]{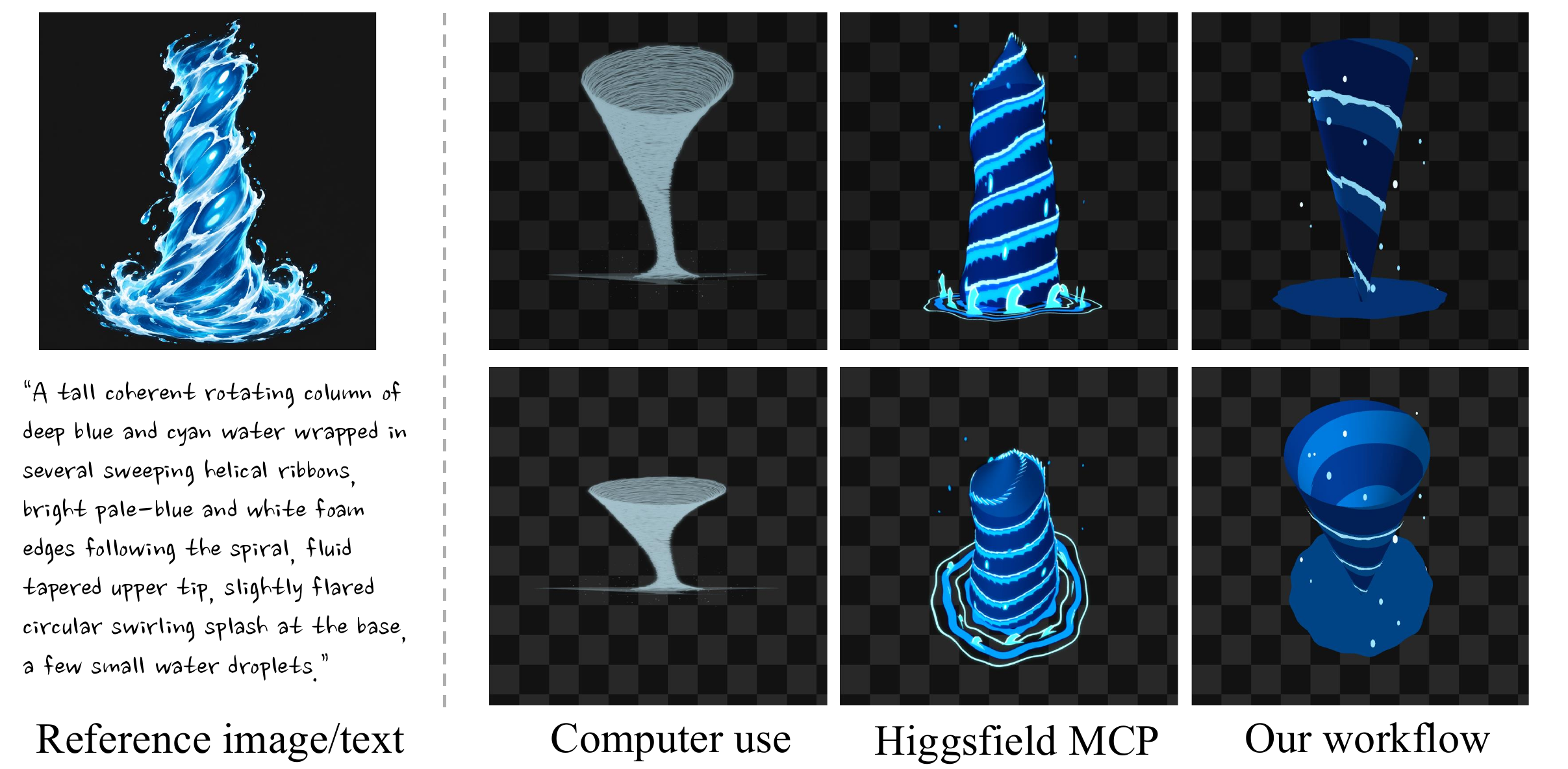}
\vspace{-3mm}
\caption{Visual comparison of three pipelines on a water tornado, all driven by GPT 6 Astra without fine-tuning, the GUI-based Computer Use, the MCP-based Codex + Higgsfield MCP, and ours; rows show two viewpoints of each project. Computer Use produces a flat 2D VFX placed in 3D space, so the second viewpoint reveals a distorted plane. Higgsfield MCP stacks rectangular facets into a vortex that neither moves nor can be edited. Ours builds the VFX from editable procedural components.}
\label{fig:workflow_comparison}
\vspace{-5mm}
\end{figure}

\begin{table*}[t]
\centering
\caption{Comparison with general-purpose models. All baselines use our skills; MEMO in thousands.}
\vspace{-3mm}
\label{tab:comparison}
\resizebox{0.84\linewidth}{!}{
\begin{tabular}{llcccccc}
\toprule
{\bf Model} & {\bf Harness} & {\bf DOVER} $\uparrow$ & {\bf VM} (\%) $\uparrow$ & {\bf ESR} (\%) $\uparrow$ & {\bf CLIP-T} $\uparrow$ & {\bf CLIP-I} $\uparrow$ & {\bf MEMO} (k) $\downarrow$ \\
\midrule
Claude Opus 5        & Claude Code & 0.2703 & {\bf 62.77} & 98.00 & 0.2439 & {\bf 0.7721} & 2.27 \\
GPT 6 Astra          & Codex       & 0.2657 & 50.00 & {\bf 99.50} & {\bf 0.2525} & 0.7531 & 0.89 \\
Qwen3.8-27B          & Pi-Agent    & 0.1365 & 10.64 & 99.00 & 0.2009 & 0.6676 & {\bf 0.33} \\
Qwen3.8-27B (Ours)   & Pi-Agent    & {\bf 0.2716} & {\bf 62.77} & 96.00 & 0.2413 & 0.7351 & 0.39 \\
\bottomrule
\end{tabular}}
\vspace{-4mm}
\end{table*}

\begin{figure*}[t]
\centering
\includegraphics[width=\linewidth]{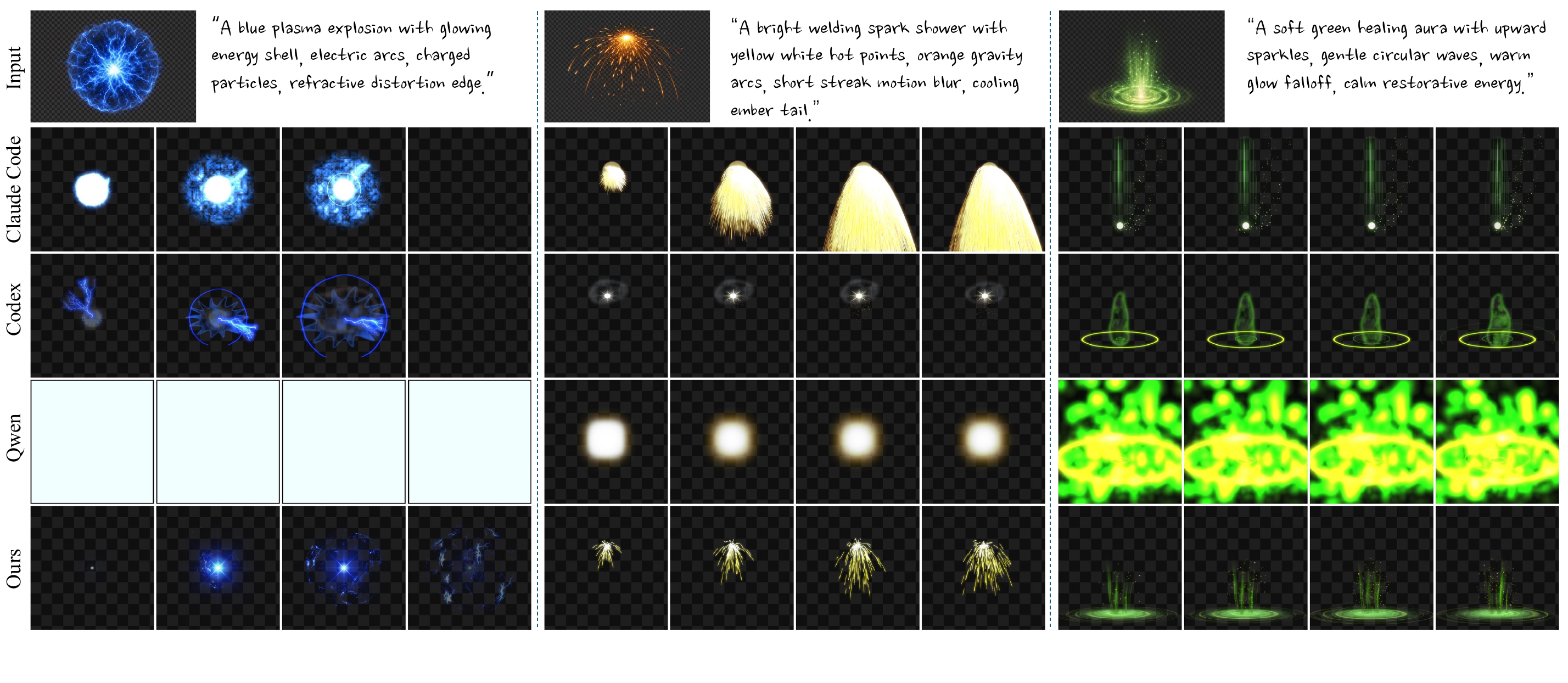}
\par\vspace{-8mm}
\caption{Qualitative comparison with general-purpose models on three VFX
cases. Each case shows the reference image and prompt above four frames per
method, sampled at matched timestamps.}
\label{fig:commercial}
\vspace{-2mm}
\end{figure*}

\noindent \textbf{Training details.}
Both agents are LoRA~\citep{hu2022lora} adapters over the Qwen3.8-27B backbone, trained by supervised fine-tuning on agent trajectories.
To build these trajectories, we run the untuned backbone in the Pi-Agent harness with our skills, using the composition plan of each training project as a script, and generate five projects per plan.
We then replace what the agent generated at each step with the cleaned project's ground truth, so that every training sample pairs a realistic context, including the harness messages, skill files, retrieved effect schemas, and any validator feedback, with the correct output.
For the Planner, the input is the reference image, the text prompt, and this context, and the output is one module of the composition plan, such as the timeline, sampled per training sample.
For the Executor, the input is the context up to a composition, and the output is that composition's JSON.
The loss is next-token cross-entropy on output tokens only; hyperparameters and the training context of each ablation are in the supplementary material.

\noindent \textbf{Benchmark.}
We construct a benchmark of 200 cases.
Each case consists of one reference image and one text prompt that specify the target VFX, plus source footage when the VFX must be composited onto existing media.
The 120 film compositing cases, organized into 20 VFX categories, are comparatively simple VFX layered onto existing footage, and the 80 game cases target the more dynamic and stylized VFX of games.
For the game cases, GPT Image 2~\citep{gptimage2} uses screenshots of 80 distinct game moves as references to generate VFX images on clean backgrounds and corresponding text prompts.
From these inputs each method generates an After Effects project, which we render for evaluation.
The categories range from fire and lava, smoke, and explosions to portals, trails, and weather VFX.
To our knowledge, no existing benchmark targets procedural VFX generation, where the output is an editable project rather than a video.
It shares no case with the training data.

\noindent \textbf{Metrics.}
We evaluate along three axes.
\textbf{DOVER} \citep{wu2023dover} is a no-reference video quality model that scores a clip from aesthetic and technical perspectives; we report its overall score.
\textbf{CLIP-T} and \textbf{CLIP-I} are CLIP \citep{radford2021clip} cosine similarities in the manner of CLIPScore \citep{hessel2021clipscore} between four generated frames and, respectively, the text prompt and the reference image, taking the best frame per case.
\textbf{Execution Success Rate (ESR)} is the percentage of cases whose JSON reconstructs into a valid After Effects project and renders to a non-empty video; stuck agents, reconstruction errors, invalid parameters, missing assets, and rendering failures all count as failures.
Failed cases enter the other metrics as an all-black video.
The second axis targets whether the VFX moves the way it should, which pixel- and embedding-based metrics are largely insensitive to.
For \textbf{VFX Motion (VM)}, we evaluate 94 cases with ground-truth directions drawn from \emph{outward}, \emph{inward}, \emph{up}, \emph{down}, \emph{left}, \emph{right}, \emph{clockwise}, and \emph{counterclockwise}. We report the percentage whose optical-flow motion estimate matches at least one ground-truth label.
The third axis measures project complexity by \textbf{Mean Estimated Manual Operations (MEMO)}, the number of atomic operations in the final project, one for each added effect, changed parameter, path vertex or tangent handle, layer or composition, and keyframe or expression, averaged over all cases and reported in thousands.
For the pipeline comparison we additionally report runtime, from prompt reading through the first successful non-blank render including reconstruction and retries, and token cost following the GPT 6 Astra pricing, where a cached input token costs 0.1 and an output token 5 times an uncached one, giving $T_{\mathrm{eq}} = T_{\mathrm{uncached}} + 0.1\,T_{\mathrm{cached}} + 5\,T_{\mathrm{output}}$.

\noindent \textbf{Pipeline comparison.}
We compare our pipeline with Computer Use and Codex + Higgsfield MCP on 20 cases using GPT 6 Astra without fine-tuning. Fig.~\ref{fig:workflow_comparison} compares their outputs.
As Table~\ref{tab:agent_efficiency} shows, our pipeline uses about a tenth of the tokens and a third of the time of the baselines.
They call a tool for every action and re-read their cached context each time, whereas generating a whole composition at once avoids this overhead.
They also approximate the VFX with many vector paths or geometric shapes, which raises MEMO, makes edits laborious, and cannot be animated.
Our procedural components expose compact parameter controls instead, yielding simpler, more editable projects.
These gains alone do not ensure production-quality VFX, motivating task-specific training.

\begin{table}[t]
\centering
\caption{User study. Top-1 percentages from 500 judgments per criterion by 25 participants on 20 randomly sampled cases, evaluating overall quality, image similarity, and text consistency.}
\vspace{-1mm}
\label{tab:user_study}
\small
\setlength{\tabcolsep}{2pt}
\begin{tabular}{llccc}
\toprule
{\bf Model} & {\bf Harness} & {\bf Overall} $\uparrow$ & {\bf Image} $\uparrow$ & {\bf Text} $\uparrow$ \\
\midrule
Claude Opus 5      & Claude Code & 39.4 & 36.4 & 39.8 \\
GPT 6 Astra        & Codex       & 11.8 & 19.4 & 14.0 \\
Qwen3.8-27B        & Pi-Agent    & \phantom{0}1.0 & \phantom{0}2.0 & \phantom{0}1.8 \\
Qwen3.8-27B (Ours) & Pi-Agent    & {\bf 47.8} & {\bf 42.2} & {\bf 44.4} \\
\bottomrule
\end{tabular}
\vspace{-4mm}
\end{table}

\begin{figure*}[t]
\centering
\includegraphics[width=1.0\linewidth]{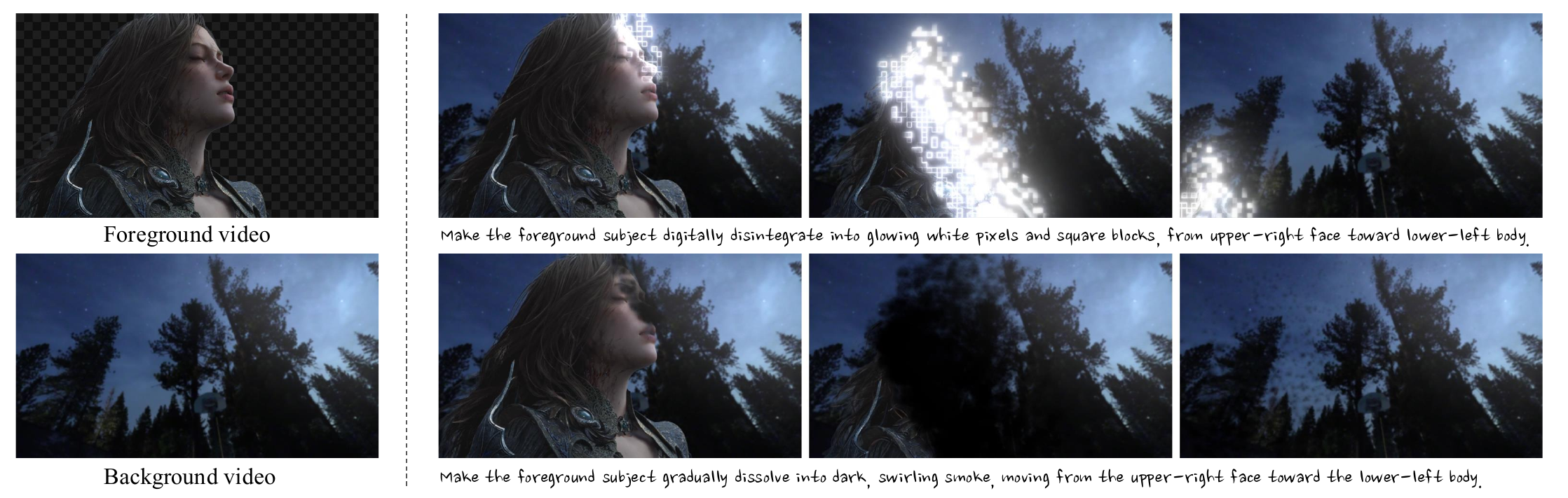}
\vspace{-5mm}
\caption{Our method composites movie VFX from foreground and background footage shown on the left, following text prompts to dissolve the subject into glowing digital pixels or dark smoke.}
\label{fig:dispersion}
\vspace{-2mm}
\end{figure*}

\begin{table*}[t]
\centering
\caption{Ablation study on our VFX benchmark. Metrics as in Table~\ref{tab:comparison}; MEMO is in thousands.}
\vspace{-3mm}
\label{tab:ablation}
\resizebox{0.84\linewidth}{!}{
\begin{tabular}{llcccccc}
\toprule
{\bf Stage} & {\bf Variant} & {\bf DOVER} $\uparrow$ & {\bf VM} (\%) $\uparrow$ & {\bf ESR} (\%) $\uparrow$ & {\bf CLIP-T} $\uparrow$ & {\bf CLIP-I} $\uparrow$ & {\bf MEMO} (k) $\downarrow$ \\
\midrule
            & Ours (full)   & {\bf 0.2716} & {\bf 62.77} & 96.00 & {\bf 0.2413} & 0.7351 & 0.39 \\
\midrule
\multirow{2}{*}{Executor Training} & w/o harness         & 0.1452 & 3.19 & 17.50 & 0.1843 & 0.5792 & 0.37 \\
                                   & w/o cleaning \& augmentation & 0.1571 & 7.45 & 83.50 & 0.1983 & 0.6487 & 0.36 \\
\midrule
\multirow{2}{*}{Planner Training}  & w/o UE data         & 0.2471 & 59.57 & {\bf 97.00} & 0.2389 & {\bf 0.7411} & {\bf 0.33} \\
                                   & w/o tutorial data   & 0.2615 & 58.51 & 95.00 & 0.2347 & 0.7219 & 0.41 \\
\midrule
\multirow{2}{*}{Inference}         & w/o planner         & 0.1626 & 35.11 & 91.50 & 0.2107 & 0.6815 & 0.62 \\
                                   & w/o skills          & 0.1529 & 10.64 & 68.50 & 0.1917 & 0.6014 & 0.81 \\
\bottomrule
\end{tabular}}
\vspace{-4mm}
\end{table*}

\noindent \textbf{Comparison with general-purpose models.}
The pipeline comparison above used an unfine-tuned GPT 6 Astra; here we keep our pipeline and skills fixed and vary the model and harness that drive them.
Baselines pair Claude Opus 5, GPT 6 Astra, and untuned Qwen3.8-27B with the off-the-shelf harnesses Claude Code, Codex, and Pi-Agent, respectively, all using the same skills.
The harness is the runtime; the skills supply the format and effect knowledge.
Our full system pairs the fine-tuned Qwen3.8-27B with the Pi-Agent harness and is denoted Qwen3.8-27B (Ours) in Table~\ref{tab:comparison}.
Our method achieves the highest DOVER score and ties the best VM.
The commercial baselines score higher on CLIP-I, and GPT 6 Astra highest on CLIP-T, which we attribute to backbones trained on far more images.
Fig.~\ref{fig:commercial} shows that several of their outputs preserve the reference appearance but change little across frames, whereas ours show component-level motion and dissipation, which frame-level similarity does not capture.
The untuned Qwen3.8-27B often produces an all-white or all-black video, as in the first case of Fig.~\ref{fig:commercial}.
It assigns wrong parameters to the adjustment layer used for color grading, which then washes out or blacks out every layer beneath it.
Such a project still renders, so its ESR stays high while DOVER and VM collapse, and fine-tuning removes this failure.
Our ESR is slightly lower because the fine-tuned agent occasionally loops and fails to terminate.

\noindent \textbf{User study.}
For a more reliable evaluation, we conduct a forced-choice user study against Claude Opus 5, GPT 6 Astra, and the untuned Qwen3.8-27B, each in its harness as in Table~\ref{tab:comparison}.
For each case a participant sees the prompt and the reference image with the four rendered results in anonymized order, and picks the single best result on three criteria, namely overall quality, similarity to the reference image, and consistency with the text prompt.
We randomly sampled a fixed set of 20 benchmark cases, and each of 25 participants judged all of them, giving 500 judgments per criterion.
As shown in Table~\ref{tab:user_study}, our method is preferred most often on all three criteria.
The margin is smallest on reference similarity, where the commercial baselines also lead on CLIP-I.

\noindent \textbf{Ablation studies.}
We ablate the main components of our approach on the same benchmark.
\emph{Training w/o harness} restricts the training context to the composition plan and previously generated project JSON, while \emph{Inference w/o skills} disables effect knowledge retrieval at inference.
\emph{w/o planner} uses our trained Executor to generate project JSON directly from the prompt, bypassing the Planner and its composition plan.
\emph{w/o cleaning \& augmentation} trains on the raw projects alone.
\emph{w/o Unreal Engine data} and \emph{w/o tutorial data} each remove one auxiliary source, and with it the supervision of the Planner's timeline, layout, and compositing modules, or of its compositing method and candidate effects.
Table~\ref{tab:ablation} reports the results.

Without harness context, outputs often deviate from the request, while omitting cleaning and augmentation misaligns component centers. Removing tutorials encourages copying training compositions, and removing UE data can leave elements nearly static. Bypassing the Planner favors simple shapes, while disabling retrieval limits effect variety. The supplementary material illustrates these tendencies.

\noindent \textbf{Movie VFX compositing.}
Given foreground footage matted by MatAnyone-E~\citep{matanyonee2026}, background, and a text prompt, our agent generates the VFX and composites it. In Fig.~\ref{fig:dispersion} the subject dissolves into glowing pixels or dark smoke.

%% file: sec/7_limitation.tex
\vspace{-2mm}
\section{Limitation}
\label{sec:limitation}

Our method accepts a text prompt, a reference image, or both, but the Planner was not trained on a large set of images paired with composition plans.
For reference images in unusual styles or with many overlapping components, it therefore sometimes fails to decompose the VFX the way an artist would.
For very long plans, the Executor sometimes fails to translate every part faithfully into JSON.
Finally, the capacity of the 27B backbone limits how much task-specific fine-tuning it can absorb without eroding its general agentic skills, so task accuracy and general agentic skill are not always preserved at once.

%% file: sec/8_conclusion.tex
\vspace{-2mm}
\section{Conclusion}
\label{sec:conclusion}

We presented VFXGen, an agentic framework that generates editable 2D and 3D VFX as After Effects projects instead of flattened videos.
A Planner decomposes the requested VFX into a composition plan, and an Executor writes it as project JSON, which our skills validate and rebuild.
To train both agents despite scarce project data, we combine artist-made AE projects with Unreal Engine assets and online tutorials.
The resulting projects are layered, parametric, and reusable, and match or surpass commercial coding agents in our benchmark metrics and user study.
With planning separated from software-specific execution, we believe the same recipe extends to game engines.

%% file: sec/X_suppl.tex
\newpage
\twocolumn[{%
\centering
\Large
\textbf{\thetitle}\\
\vspace{0.5em}Supplementary Material \\
\vspace{1.0em}
\normalsize
\begin{minipage}{\textwidth}
\centering
\includegraphics[width=\linewidth]{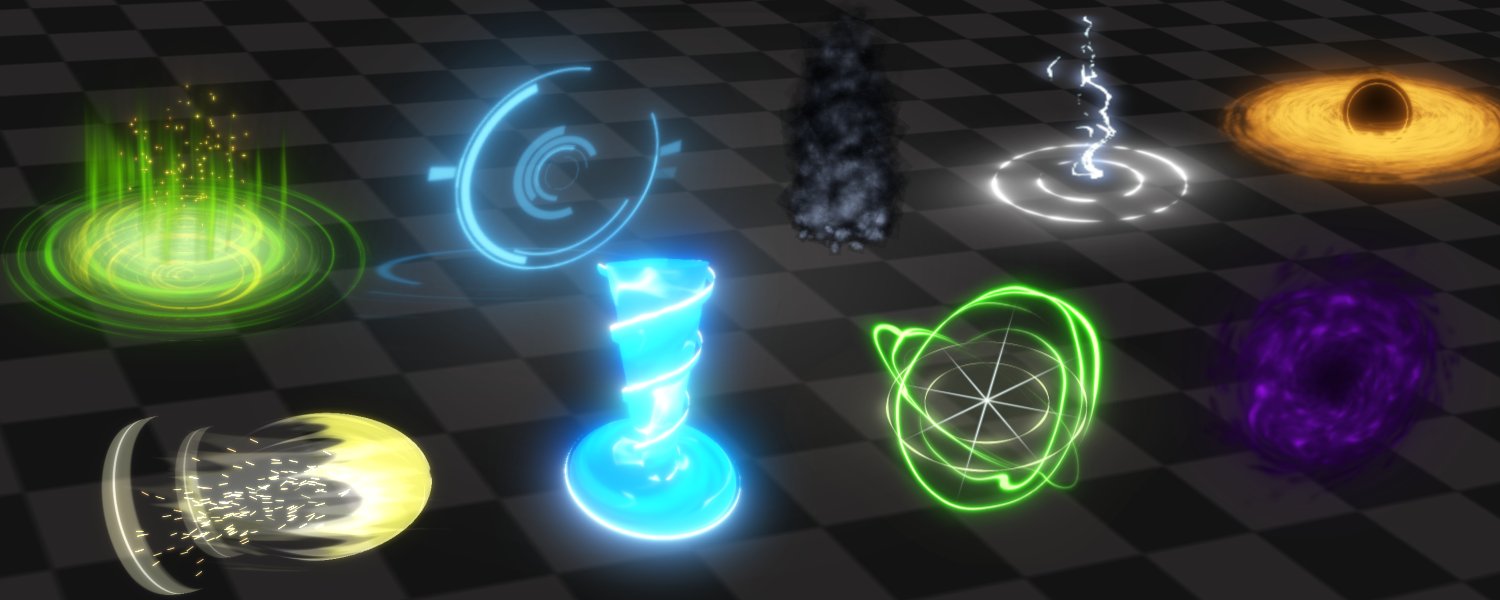}
\captionof{figure}{VFX assets generated by our method, shown in perspective over a checkerboard ground plane: smoke, lightning, a water tornado, a magic circle, a holographic ring, a black hole, and an energy vortex.}
\label{fig:suppl_gallery}
\end{minipage}
\vspace{0.5\baselineskip}
}]

This document expands the main paper.
It presents visualizations of generated projects, the dataset, the benchmark, training details, the metrics, the user study, and additional experiments.

\section{Visualization of Generated Projects}
\label{sec:suppl_anatomy}
\begin{figure*}[t]
\centering
\includegraphics[width=\linewidth]{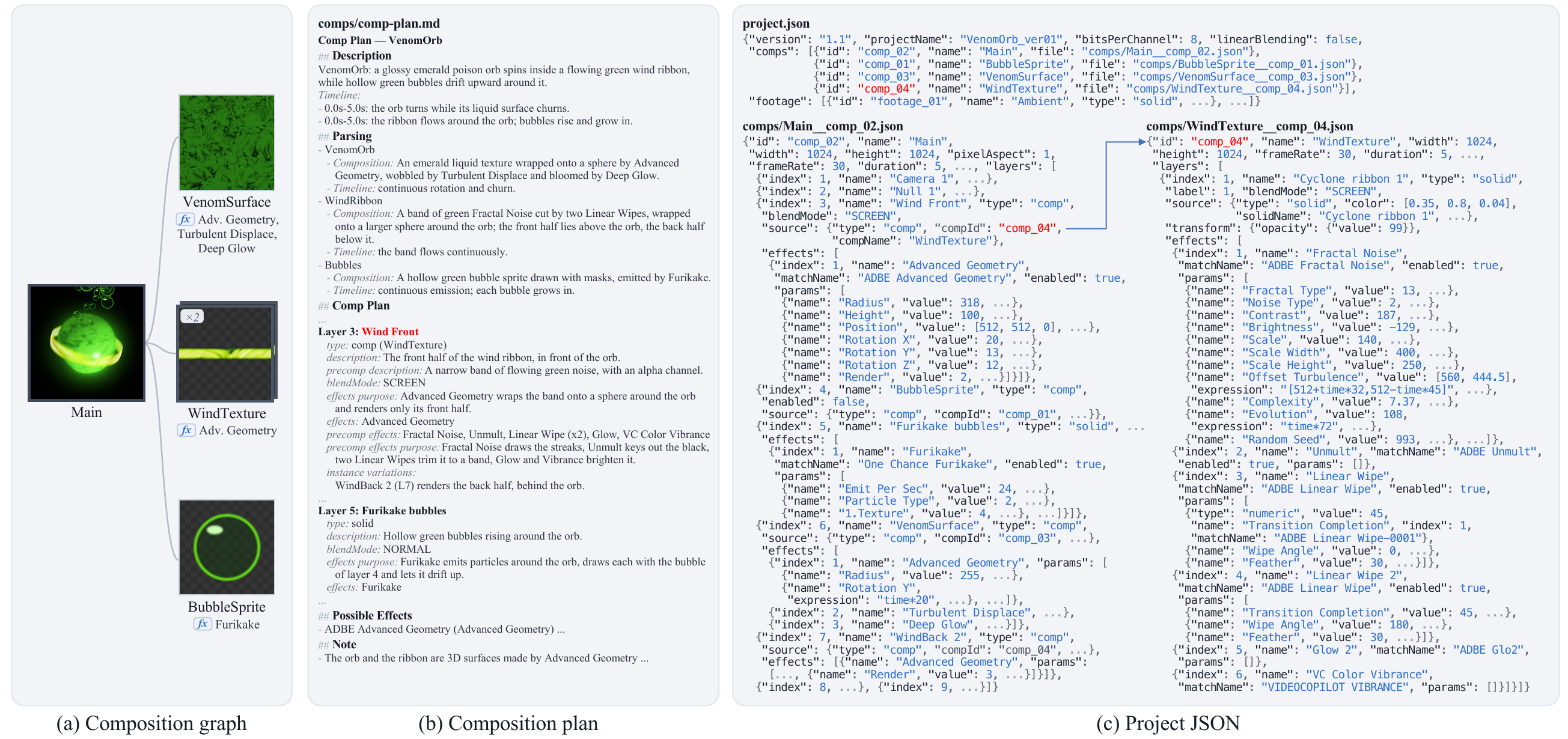}
\caption{A generated venom-orb project, in the form that also serves as a training sample. (a) The composition graph: Main contains the orb, a texture wrapped onto a sphere by Advanced Geometry, a wind ribbon used twice, and bubbles, a sprite emitted by Furikake. (b) The composition plan written by the Planner: a description with a timeline, the parsing into components, one entry per layer with its type, effects, and their purposes, the possible effects, and notes. (c) Excerpts of the project JSON written by the Executor: \texttt{project.json} indexes the compositions, and each composition file lists its layers with their sources, effects, parameters, and expressions. The highlighted \texttt{compId} links the Wind Front layer of Main to the WindTexture composition.}
\label{fig:suppl_comp_graph}
\end{figure*}

Fig.~\ref{fig:suppl_gallery} shows a gallery of VFX assets generated by our method, each an editable After Effects project built from procedural components.
Fig.~\ref{fig:suppl_comp_graph} visualizes one such project in our representation: its composition graph, the composition plan written by the Planner, and excerpts of the project JSON written by the Executor, which are also the targets of the two agents in training.

\section{Dataset}
\label{sec:suppl_data}
This section describes how we collect and process After Effects projects, Unreal Engine assets, and online tutorials, and augment the resulting After Effects data. Our After Effects projects range from individual building blocks to complete VFX assets, as illustrated in Fig.~\ref{fig:suppl_dataset}. To prepare artist-made assets for training and augmentation, we reorganize them into a consistent composition hierarchy through the cleaning procedure illustrated in Fig.~\ref{fig:suppl_cleaning}.

\subsection{After Effects Projects}
\label{sec:suppl_cleaning}
\noindent\textbf{Plugins.}
Besides the built-in effects of After Effects, the projects use a few common third-party plugins: Sapphire~\citep{sapphire2026}, Trapcode Particular~\citep{trapcode2026}, Saber~\citep{saber2016}, Color Vibrance~\citep{colorvibrance}, Deep Glow 2~\citep{deepglow2}, and Furikake~\citep{furikake2025}.
Emitters are realized with Trapcode Particular and Furikake.
Shapes are realized with \emph{Advanced Geometry}, a plugin we wrote that wraps a texture composition onto a sphere, a cylinder, a cone, a paraboloid, or a truncated cone, and exposes the radius, height, position, and rotation of the geometry, its UV projection, and a simple lighting model with ambient, diffuse, specular, roughness, metal, and bump terms.

\begin{figure*}[t]
\centering
\includegraphics[width=\linewidth]{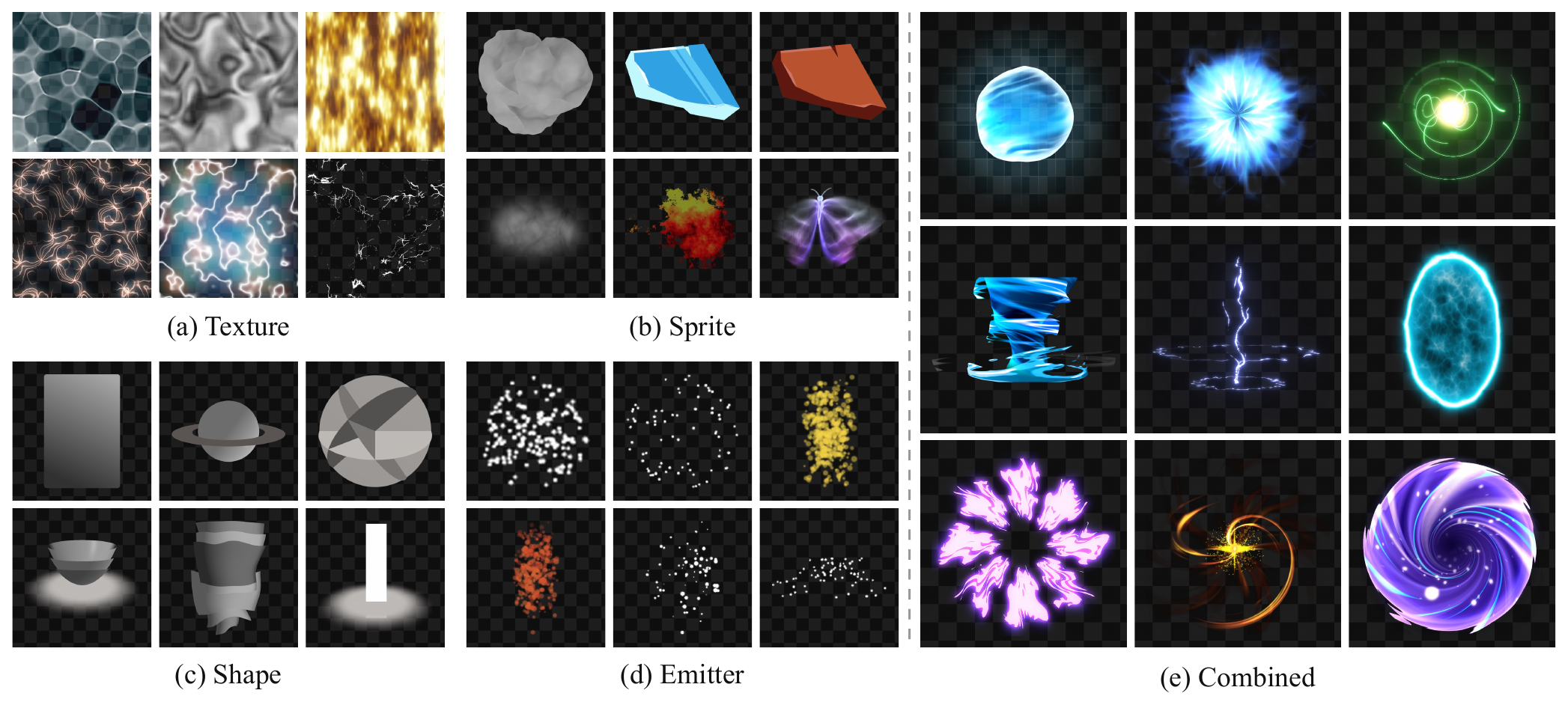}
\caption{Samples from our After Effects projects, rendered over a checkerboard to show transparency. (a)--(d) Single-component projects, one building block each: (a) parametric textures built from fractal noise and Sapphire presets, (b) sprite animations drawn as scripted masks, (c) shape animations that wrap a material onto 3D geometry, and (d) emitter animations selected from the Trapcode Particular presets. (e) Artist-made VFX assets, which combine several such components into a complete VFX.}
\label{fig:suppl_dataset}
\end{figure*}

\noindent\textbf{Single-component projects.}
In the hierarchy of Fig.~\ref{fig:production} of the main paper, a component is a texture wrapped onto a shape or a sprite scattered by an emitter, and each of these four parts is a building block.
As shown in Fig.~\ref{fig:suppl_dataset}(a)--(d), each single-component project contains one building block.
The Executor therefore sees many clean examples of how a single texture, shape, sprite, or emitter is written.
The 200 textures are parametric and built from effects rather than image files. An artist created them by selecting presets across different categories from the Fractal Noise Browser script~\citep{fractalnoisebrowser} and the Sapphire preset browser.
The 80 shape animations are shape templates that artists composed with Advanced Geometry, each animating a different type of geometry.
Each of the 127 sprite animations starts from a reference image: Codex first draws the sprite as a mask from the image, and then, given the drawn mask, writes a Python script that regenerates the same shape as a mask path in the JSON exported from the After Effects project.
We keep the script rather than the coordinates it produces, so that a sprite is a short program with a few parameters instead of a long list of vertices, which keeps it within the context window and is easier to learn than reproducing coordinates.
Trapcode Particular provides 548 particle effect presets. We retain 325 supported by our project conversion pipeline and store them as emitter animations.
This yields 732 single-component projects in total: 200 parametric textures, 325 emitter animations, 127 sprite animations, and 80 shape templates.

\begin{figure*}[t]
\centering
\includegraphics[width=\linewidth]{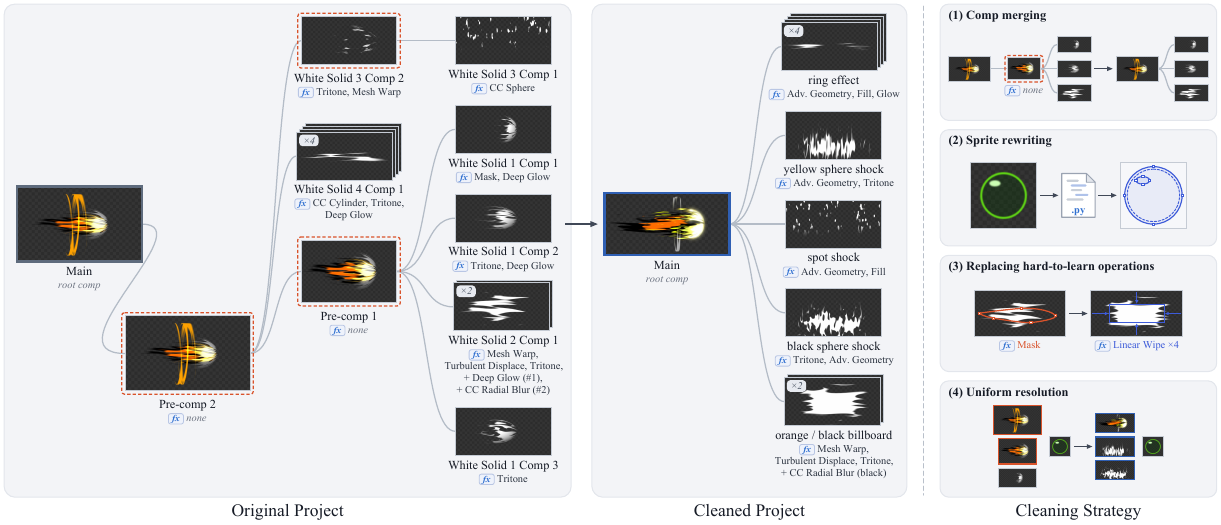}
\caption{Cleaning an artist-made project. Left: the original project nests pre-compositions and solids with their effects in the order the artist worked. Red dashed boxes mark the compositions that comp merging unpacks. Middle: the cleaned project keeps one composition per component, a ring, three shock waves, and a billboard, directly under Main, with the shape operation applied on the layer that references each texture composition. Right: the four cleaning steps, one sketch each. (1) Comp merging: a pre-composition without a shape transform that merely holds many sub-layers is unpacked, and its sub-layers are collapsed one level up. (2) Sprite rewriting: primarily static sprite shapes are rendered to images and redrawn by Codex with masks, stored as Python scripts rather than long coordinate sequences. (3) Replacing hard-to-learn operations: non-semantic mask animations controlling texture evolution are replaced with parametric effects such as Linear Wipe. (4) Uniform resolution: all non-sprite compositions share one resolution, and effect anchor points are centered within their compositions. The tagging step of the text completes the procedure.}
\label{fig:suppl_cleaning}
\end{figure*}

\noindent\textbf{Artist-made projects.}
As shown in Fig.~\ref{fig:suppl_dataset}(e), the 426 artist-made projects are complete VFX assets that combine several components.
An asset contains more than 20 compositions on average, many of which serve only to apply global spatial transformations or opacity adjustments to their contents.
These intermediate compositions reflect individual artists' editing workflows, and the projects are not consistently organized into emitter--sprite or shape--texture components.
This structural variability makes it difficult for the model to learn a consistent project hierarchy.
We therefore clean every project by hand in five steps, as shown in Fig.~\ref{fig:suppl_cleaning}.

\emph{Comp merging.}
A pre-composition that applies no shape transform or similar operation and merely holds sub-layers is unpacked, and its sub-layers are collapsed one level up.
In Fig.~\ref{fig:suppl_cleaning}, the red dashed boxes mark the compositions that are merged in this way.
After merging, each composition reaching the main composition denotes one meaningful unit of the VFX, a shape, a sprite, an emitter, or a texture, and components whose semantics are three-dimensional are rebuilt with Advanced Geometry.

\emph{Sprite rewriting.}
This step primarily handles static sprite shapes, whose masks define recognizable contours.
We render each sprite to an image and have Codex redraw its shape with masks, as for the single-component sprites above.
We save the Python script that generates these masks as the sprite's representation, reducing the amount of training data and avoiding overfitting to long coordinate sequences or exceeding the context window.

\emph{Replacing hard-to-learn operations.}
Parametric texture animation often relies on animated masks that reveal, hide, or reshape parts of a texture over time.
Unlike the primarily static masks defining sprite shapes, these mask animations don't encode any semantic structure, making their vertex trajectories difficult to learn.
Thus, we replace these mask animations with parametric effects such as Linear Wipe, whose parameters provide a simpler representation of the texture's temporal evolution.

\emph{Uniform resolution.}
We standardize all non-sprite compositions to the same resolution and center effect anchor points within their respective compositions.
Together, these steps give the components a consistent spatial reference and prevent offsets caused by mismatched resolutions or anchor points when the components are combined in the main composition.

\emph{Tags.}
Finally, we tag the textures, shapes, sprites, and emitters of each cleaned project. The tags describe texture morphology, such as vertical or horizontal patterns, categories such as fire or water, and overall shape. These tags guide the recombination of compatible building blocks in both artist-made and single-component projects, as detailed in the augmentation procedure below.

\noindent\textbf{Annotation.}
For each composition in a cleaned project, we use GPT 6 Astra and Codex to annotate three types of information: its semantic content when rendered on its own, its semantic content after effects are applied to the layer that references it in a parent composition, and the names of the effects used.
These annotations form the project's composition plan, which supervises the Planner and conditions the Executor's generation of composition JSONs.
We verify the annotations through an HTML review page that displays each rendered composition alongside its descriptions and effect names. We manually review every annotation and correct any errors.

\noindent\textbf{After Effects project augmentation.}
\label{sec:suppl_augmentation}
The uniform structure of the cleaned projects lets us create new projects by recombining their building blocks, guided by tags that we attach to the single-component projects and, after cleaning, to the artist-made projects.

\emph{Texture tags.}
Every texture carries two kinds of annotation.
First, it is assigned a category, such as water, fire, sand, or celestial.
Second, we annotate its form along three dimensions. Direction is vertical, horizontal, diagonal, or isotropic. Structure is ring-shaped or radial, and density is dense or sparse.

\emph{Shape tags.}
Every layer of a shape template, drawn in its own shade of gray in Fig.~\ref{fig:suppl_dataset}(c), is annotated with the texture categories and forms it accepts.
In the ringed planet of Fig.~\ref{fig:suppl_dataset}(c), for example, the central sphere accepts fire, water, sand, or celestial textures with a horizontal or isotropic form, and the ring accepts ring-shaped textures.

\emph{Recombination.}
For each layer of a shape template, we look up the textures whose tags match the layer and build one project per matching texture.
Sprites and emitters carry tags of the same kind and are matched in the same way, and the artist-made projects are recombined through the tags of their layers as well.
This yields 7,122 shape--texture projects, 11,429 sprite--emitter projects, and 4,824 artist-derived projects.
We resample the rotation, scale, and radius of the shape.
For emitters, the particles per second, velocity, gravity, air resistance, the emitting layer, and the particle size and color are exposed as variables that can be set through a Python script, and they keep their default values during augmentation.
Particular's \emph{Size over Life} curve cannot be reconstructed through our JSON interface.
We therefore record lifetime-dependent parameters, including \emph{Size over Life} and \emph{Opacity over Life}, separately and apply the corresponding size and opacity keyframe settings directly to the sprite.
This represents the particle's lifetime animation through sprite keyframes instead of relying on reconstruction of the plugin's curve controls.
Every augmented project is rendered and its compositions are described by GPT 6 Astra, so that it can be used like a cleaned original project.

\subsection{Unreal Engine VFX Assets}
\label{sec:suppl_ue}
The assets were purchased from the Unreal Engine marketplace.
From the purchased packs we selected the VFX that have a clear animation, covering explosions, air flows, energy orbs, and other common types.
To keep the extraction uniform, we discarded every VFX built on the legacy Cascade particle system and kept only those built on Niagara.
We treat each emitter in a Niagara system as a building block. Decomposing the 1,128 assets in this way yields 8,273 building blocks. For each block, a script extracts its timeline, spatial extent, and compositing relationships with the other blocks.
We then render every block on its own, assemble six of its frames into a short sequence, and have Codex describe the block from this sequence.
Finally, Codex writes the composition plan of the asset in the format of our plan template, taking the extracted timelines and the block descriptions as input, so that the asset supervises the timeline, layout, and compositing-method modules of the Planner.

\subsection{Online Tutorials}
\label{sec:suppl_tutorials}
We transcribe the narration of each tutorial with Whisper~\citep{radford2023whisper}.
The reference image is chosen among candidate frames of the video, namely its cover frame and the frames at which the narrator says ``this'' or its counterpart in the other three languages, since these words usually coincide with the moment the finished VFX is shown.
For each tutorial, the agent selects the candidate frame that best shows the target VFX. We use this frame as the reference image and have the agent write the corresponding text prompt.
Claude Code then extracts from the transcript the compositing method and the candidate effects of a plan.

\begin{figure*}[t]
\centering
\includegraphics[width=\linewidth]{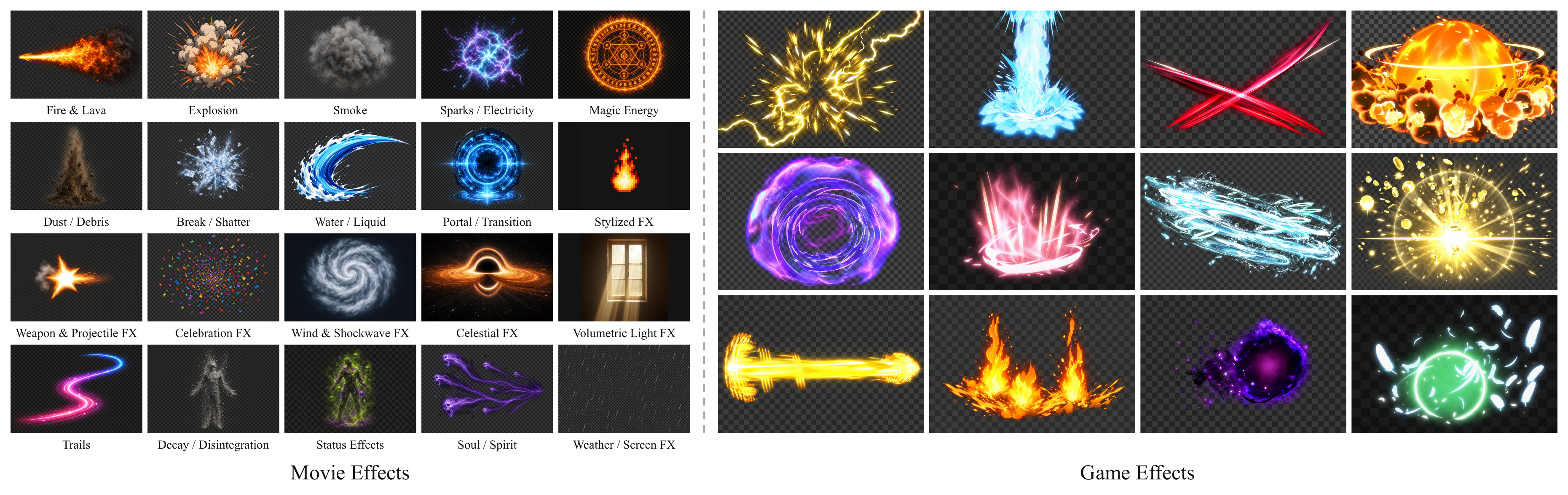}
\caption{Reference images of the benchmark. The 120 film-compositing cases fall into 20 categories, shown with one example each: fire and lava, explosion, smoke, sparks and electricity, magic energy, dust and debris, break and shatter, water and liquid, portal and transition, stylized VFX, weapon and projectile VFX, celebration VFX, wind and shockwave VFX, celestial VFX, volumetric light VFX, trails, decay and disintegration, status effects, soul and spirit, and weather and screen VFX. The 80 game cases are derived from distinct moves in Pok\'{e}mon Champions and cover more dynamic and stylized VFX. Twelve are shown, with reference images generated by GPT Image 2 from game screenshots.}
\label{fig:suppl_benchmark}
\end{figure*}

\section{Benchmark}
\label{sec:suppl_benchmark}
Each of the 200 cases pairs one reference image with one text prompt, and cases that composite onto existing media also provide the source footage.
The 120 film cases are organized into 20 categories, and Fig.~\ref{fig:suppl_benchmark} shows one reference image for each of them next to examples of the game cases.
We drafted the film-case prompts with GPT and reviewed them manually. We removed prompts that duplicated another VFX in meaning or category, including variants differing only in color, and added prompts covering different styles. We then generated each reference image from the revised prompt with GPT Image 2~\citep{gptimage2}.
For the game cases, we select 80 distinct moves from Pok\'{e}mon Champions and capture screenshots of their visual effects. We provide each screenshot to GPT Image 2~\citep{gptimage2} as a reference input to generate a VFX image on a clean background and a corresponding text prompt. Each generated image--prompt pair forms one benchmark case.

\section{Training Details}
\label{sec:appendix}

\subsection{Training Data}
\label{sec:suppl_training_data}
\begin{figure*}[t]
\centering
\includegraphics[width=0.92\linewidth]{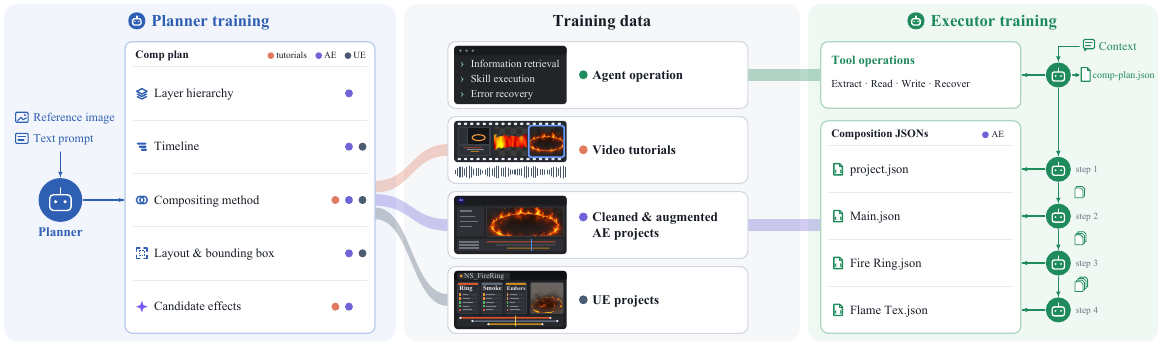}
\caption{Training data and the agent each source supervises. The Planner on the left is trained to map a reference image and prompt to a composition plan. The dots next to each plan part mark its sources, with orange for tutorials, purple for AE projects, and gray for Unreal Engine projects. AE projects supervise every part, Unreal projects the timeline, compositing method, and layout, and tutorials the compositing method and candidate effects. The Executor on the right is trained on the cleaned and augmented AE projects, writing one composition JSON per step, and on the agent-operation samples shown in green, which supervise the tool operations of the harness: extracting, reading, writing, and recovering from errors.}
\label{fig:training_data}
\end{figure*}

Fig.~\ref{fig:training_data} maps each training source to the agent and output modules it supervises. Table~\ref{tab:suppl_sampling} gives the corresponding data pools and their sampling probabilities.

\noindent\textbf{Planner.}
The Planner is trained on After Effects projects, Unreal Engine assets, and online tutorials.
The target of every sample is one of the five modules of the composition plan, the layer hierarchy, the timeline, the compositing method, the layout, and the candidate effects.
The After Effects samples come only from the 4,824 artist-derived projects.
For each of them, the render of the main composition at frame 10 is the reference image, GPT 6 Astra writes the text prompt from this render, and Codex reverse-engineers the project file into the five modules of our plan template.
The Unreal Engine samples pair the 1,128 assets with their Codex-generated plans to supervise the timeline, layout, and compositing method.
The 4,030 tutorials supervise the compositing method and candidate effects. Each sample uses the selected key frame as its reference image and the agent-written prompt as its text input.
A batch draws 60\% of its samples from the After Effects projects, 20\% from the Unreal Engine assets, and 20\% from the tutorials.

\noindent\textbf{Executor.}
The Executor is trained on After Effects projects only, one sample per composition, drawing 30\% of a batch from each of the shape--texture, sprite--emitter, and artist-derived projects.
The remaining 10\% are 1,500 harness-operation samples, 500 for each of three basic operations of the agent in the harness.
These operations are extracting the candidate effects from the composition plan, choosing and reading the skills that the prompt calls for, and recovering from a failed read or write with the error message in context.
We obtain the samples by editing the key content in the contexts of the original Pi-Agent runs.
They keep the fine-tuned Executor from losing its general agentic ability and from looping on a failed operation.

\begin{table}[t]
\centering
\caption{Training pools of the two agents and the probability with which a batch draws from each. Counts are projects, assets, or tutorials, except for the harness-operation pool, whose count is samples.}
\label{tab:suppl_sampling}
\small
\setlength{\tabcolsep}{4pt}
\resizebox{\linewidth}{!}{
\begin{tabular}{llrr}
\toprule
\textbf{Agent} & \textbf{Pool} & \textbf{Count} & \textbf{Prob.} \\
\midrule
\multirow{3}{*}{Planner} & Artist-derived projects (all five modules) & 4,824 & 60\% \\
 & Unreal Engine assets (timeline, layout, compositing) & 1,128 & 20\% \\
 & Online tutorials (compositing, candidate effects) & 4,030 & 20\% \\
\midrule
\multirow{4}{*}{Executor} & Shape--texture projects & 7,122 & 30\% \\
 & Sprite--emitter projects & 11,429 & 30\% \\
 & Artist-derived projects & 4,824 & 30\% \\
 & Harness-operation samples & 1,500 & 10\% \\
\bottomrule
\end{tabular}}
\end{table}

\subsection{Trajectory Construction}
\label{sec:suppl_trajectories}
Both agents are trained on agent trajectories rather than bare input-output pairs.
To build them, we run the untuned backbone in the Pi-Agent harness with our skills, using the composition plan of each training project as a script, and generate five projects per plan.
We replace the agent's output at each step with the project ground truth while retaining the context, including harness messages, skill files, retrieved effect schemas, and validator feedback. Each training sample thus pairs the context at a generation step with its supervised output. For revision steps, we retain the validator's report as a tool result so that the model learns to correct errors after a failed check.

\noindent\textbf{Planner training samples.}
Each Planner training sample includes the system prompt, the Planner skill, the reference image, and the text prompt, and asks for one module of the plan with the prompt ``Given the reference image $\langle$image$\rangle$ and the text prompt $\langle$prompt$\rangle$, help me generate the $\langle$module$\rangle$ of the visual effect composition plan using the template in $\langle$skill$\rangle$'', where the module is one of the five plan modules.
The supervised output is the requested plan module, written to \texttt{comp-plan.md}.

\noindent\textbf{Executor training samples.}
Each Executor training sample targets one composition of a project.
Its context holds the system prompt, the skills, the reference image, the text prompt, the effect parameters retrieved for the composition, the description of the composition in \texttt{comp-plan.md}, and the composition JSONs written before it. The target is the JSON of the requested composition.
The harness-operation samples have the same form, with a tool action as the target.

\noindent\textbf{On-the-fly augmentation.}
Each sample of either agent is conditioned at random on the reference image only, the text prompt only, or both, with the absent input removed from the prompt, so that the agents learn to work from either.
For the Executor, we additionally apply context dropout in one of two forms, dropping either everything but the description of the composition from \texttt{comp-plan.md} or only the previously written composition JSONs.

\subsection{Training Objective}
\label{sec:suppl_objective}
Both agents are trained by supervised fine-tuning with the standard next-token cross-entropy loss,
\begin{equation}
\mathcal{L}(\theta) = -\sum_{t \in \mathcal{S}} \log p_\theta\!\left(y_t \mid y_{<t}, c\right),
\end{equation}
where $c$ is the context of a sample, $y$ is its target, and $\mathcal{S}$ indexes the tokens of the target, a plan module for the Planner and a composition JSON for the Executor.
We compute the loss only on target tokens and mask all context tokens, including the system prompt, skills, retrieved effect schemas, and tool results.
There is no auxiliary loss and no reinforcement learning, and the rendered result never enters the training.

\begin{table*}[t]
\centering
\caption{MEMO counting rules. Each listed item counts as one operation.}
\label{tab:suppl_memo}
\small
\setlength{\tabcolsep}{5pt}
\resizebox{0.90\linewidth}{!}{
\begin{tabular}{lll}
\toprule
\textbf{Group} & \textbf{Category} & \textbf{One operation for} \\
\midrule
\multirow{3}{*}{Structure} & Composition & each distinct composition, counted once regardless of reuse \\
 & Layer & each layer, including duplicates \\
 & Footage import & each imported footage file \\
\midrule
\multirow{3}{*}{Content} & Effect & each effect on a layer \\
 & Layer style & each Photoshop-style layer effect, including shadow, glow, bevel, and stroke \\
 & Mask or shape path & each mask/shape, fill, stroke, operator, path vertex, or nonzero tangent handle \\
\midrule
\multirow{2}{*}{Values} & Property change & each non-default property, counting a vector or color once \\
 & Keyframe or expression & each keyframe or expression \\
\midrule
\multirow{2}{*}{Relations} & Parent or matte & each parent link or track matte \\
 & Layer setting & each non-default layer switch or timing value, including blend mode and in/out time \\
\bottomrule
\end{tabular}}
\end{table*}

\subsection{Hyperparameters}
\label{sec:suppl_hyper}
Both agents are obtained by supervised fine-tuning of the same Qwen3.8-27B \citep{qwen38} backbone, each with its own LoRA \citep{hu2022lora} adapter, trained with Unsloth \citep{unsloth2023} and TRL \citep{vonwerra2020trl}.
LoRA targets the Q/K/V/O projections in full-attention layers and the gate/up/down projections in language-model MLPs, with rank 32 and scaling factor $\alpha = 64$.
All original backbone parameters, including those of the vision encoder, are frozen.
Training runs in BF16 on four NVIDIA H200 GPUs with distributed data parallelism and gradient checkpointing, at a per-device batch size of 1 with two gradient accumulation steps, for an effective global batch size of 8.
We optimize with 8-bit AdamW \citep{loshchilov2019adamw,dettmers2022eightbit} at a learning rate of $10^{-4}$ under cosine decay with three warmup updates, $\beta_1 = 0.9$, $\beta_2 = 0.999$, $\epsilon = 10^{-8}$, no weight decay, and gradient clipping at 1.0.
We train the Planner for 100k optimizer updates and the Executor for 200k using the same optimizer settings. Both use a maximum sequence length of 16{,}384 tokens without sequence packing. We exclude samples exceeding this limit rather than truncate them. Because batches are sampled from the sample pools with fixed probabilities, training does not follow complete passes through the data. We therefore report optimizer updates rather than epochs.

\begin{figure}[t]
\centering
\includegraphics[width=\linewidth]{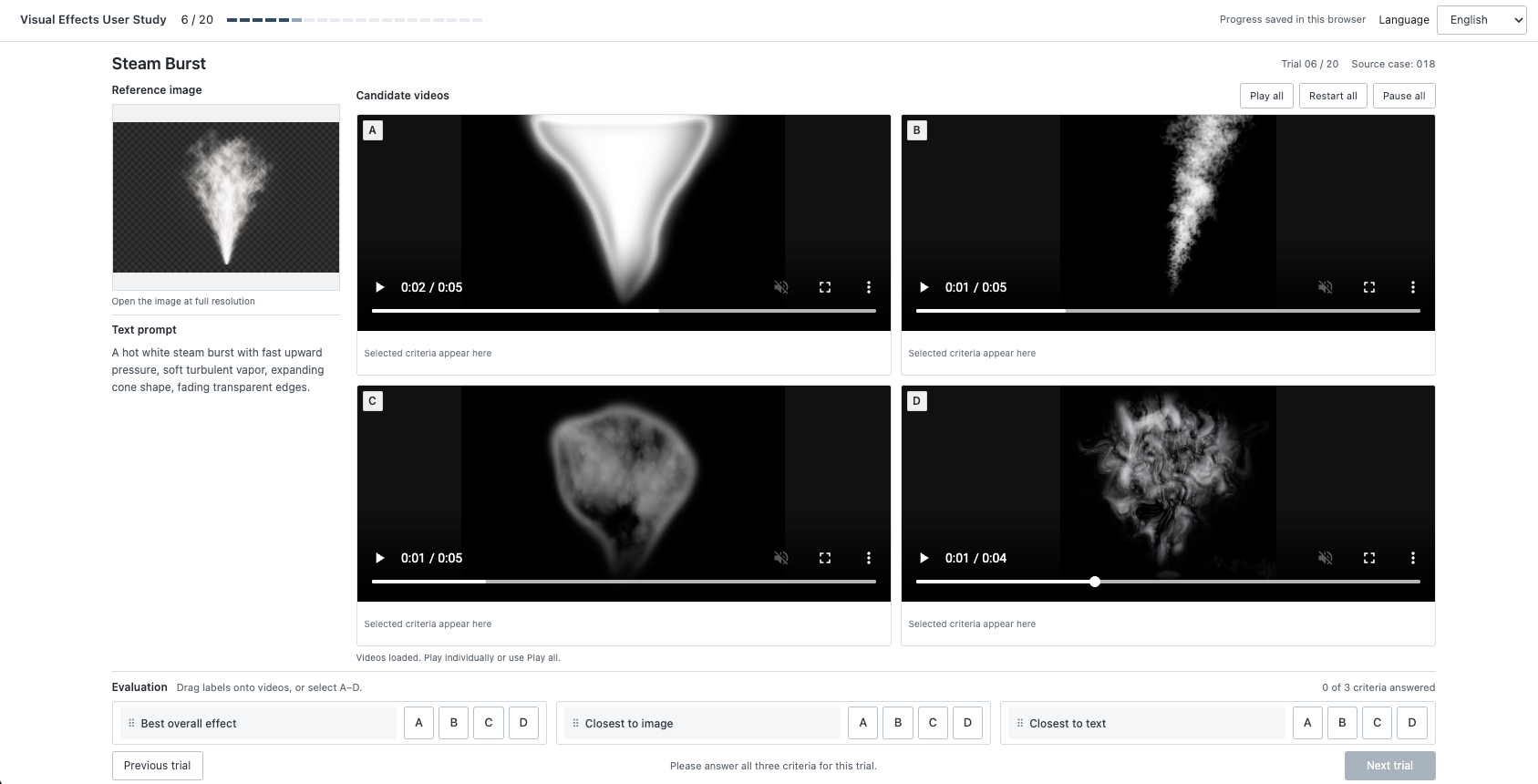}
\caption{The user-study interface, shown on one trial. Left: the reference image and the text prompt. Middle: the four candidate videos, labeled A to D in a randomized order, with controls to play them individually or together. Bottom: the three criteria, each assigned to one video by dragging its label onto the video or by clicking a letter. The trial advances only after all three criteria have been answered.}
\label{fig:suppl_user_study}
\end{figure}

\section{Experiments}
\label{sec:suppl_experiments}

\subsection{Metric Details}
\label{sec:suppl_metrics}
The main paper defines DOVER, CLIP-T, CLIP-I, and ESR. Here we detail our two proposed metrics, VM and MEMO.

\begin{figure*}[t]
\centering
\includegraphics[width=0.88\linewidth]{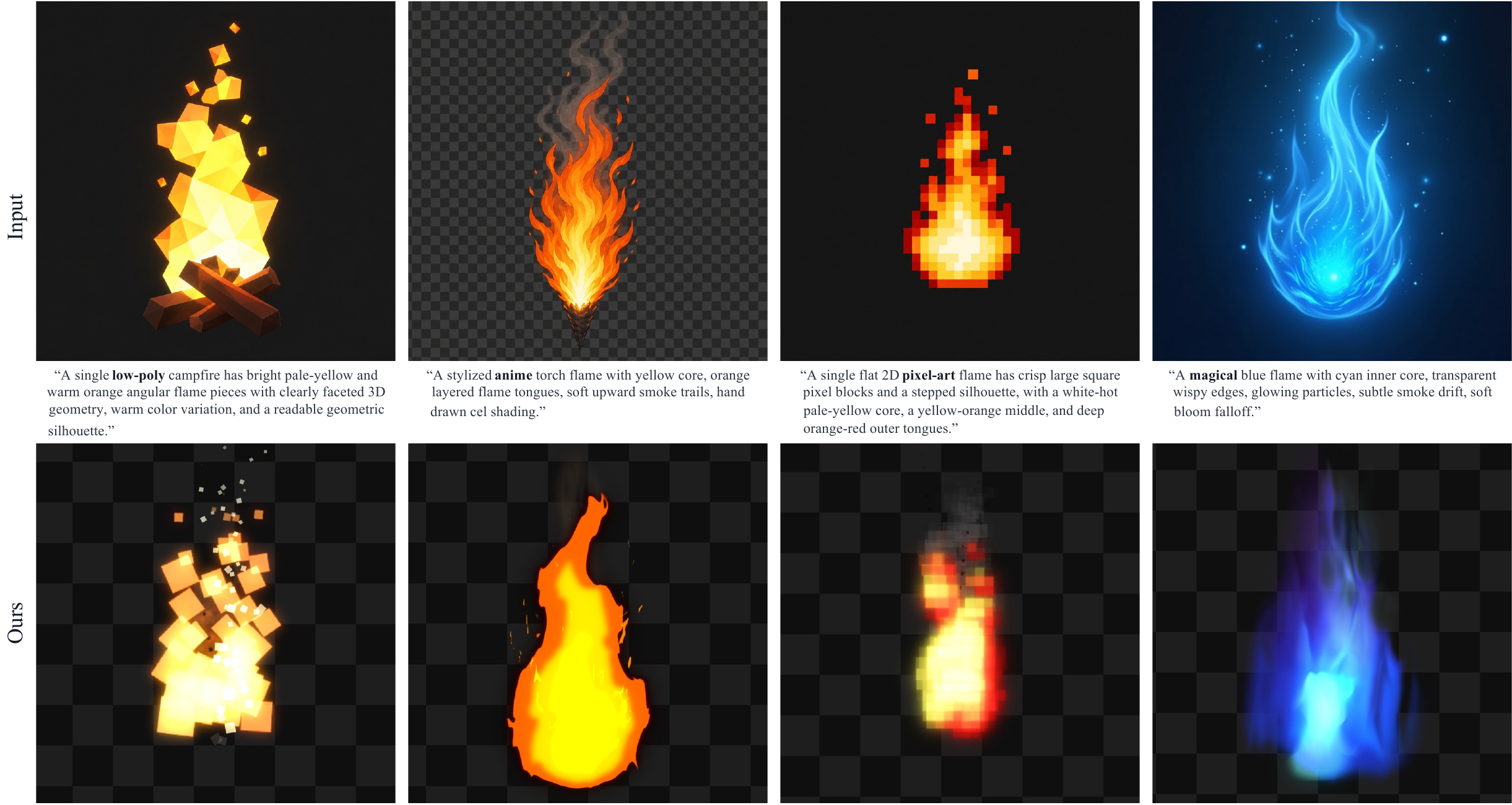}
\caption{VFX in different styles. Four flames of the benchmark, requested as a low-poly, an anime, a pixel-art, and a magical flame. Top: the reference image and the text prompt of each case, with the style term in bold. Bottom: one frame from each generated result. All results are editable After Effects projects.}
\label{fig:suppl_styles}
\end{figure*}

\noindent\textbf{VFX Motion (VM).}
VM compares the expected motion direction with a geometric estimate of motion in the generated video. This estimate uses neither the prompt nor a language model.
Each video is resized to a longest side of 448 pixels and sampled at 12 frames per second.
In every frame we separate the VFX from the uniform background, place sample points on a six-pixel grid inside it, and compute DIS optical flow~\citep{kroeger2016dis} to the next frame, keeping only the points that pass a forward-backward consistency check.
We then fit the similarity motion model $v = t + a\,r + b\,Jr$ to the flow by robust least squares, where $r$ is the position relative to the centroid of the points and $J$ is a 90-degree rotation, so that $t$ gives the translation, $a$ the expansion rate, and $b$ the angular velocity.
A frame pair receives the label \emph{left}, \emph{right}, \emph{up}, \emph{down}, \emph{outward}, \emph{inward}, \emph{clockwise}, or \emph{counterclockwise} for every component whose rate exceeds a threshold, is supported by at least 62\% of the points, and carries at least 22\% of the overall speed. The thresholds are 0.012 of the short image side per second for translation, 8 degrees per second for rotation, and 0.08 per second for expansion.
We pool frame-pair labels over 0.5-second windows. A label is assigned to the clip if it holds in at least one window and for at least 0.15 seconds in total. Clips with too few trackable points are marked \emph{unreliable}, and those without consistent motion are marked \emph{unclear}. Neither status counts as a match.
For the ground truth, we first had Claude annotate every benchmark case with its expected motion labels from the same vocabulary, then checked each annotation by hand and corrected every wrong one.
The 94 cases with an unambiguous expected motion form the VM set, and the remaining 106, whose VFX flicker, pulse, or dissolve in place, are excluded.
A case is correct when at least one predicted label matches one of its ground-truth labels, a missing or failed video is incorrect, and VM is the fraction of correct cases over the 94.

\begin{table}[t]
\centering
\caption{Per-category MEMO counts for the water-tornado projects in Fig.~\ref{fig:workflow_comparison}. All methods use the same counting rules, excluding properties with unknown defaults.}
\label{tab:suppl_memo_example}
\small
\setlength{\tabcolsep}{3pt}
\resizebox{\linewidth}{!}{
\begin{tabular}{llrrr}
\toprule
\textbf{Group} & \textbf{Category} & \textbf{Computer Use} & \textbf{Higgsfield} & \textbf{Ours} \\
\midrule
\multirow{3}{*}{Structure} & Composition & 3 & 2 & 4 \\
 & Layer & 37 & 246 & 10 \\
 & Footage import & 0 & 0 & 0 \\
\midrule
\multirow{3}{*}{Content} & Effect & 38 & 3 & 4 \\
 & Layer style & 0 & 0 & 0 \\
 & Mask or shape path & 32,320 & 5,720 & 4,917 \\
\midrule
\multirow{2}{*}{Values} & Property change & 311 & 2,153 & 126 \\
 & Keyframe or expression & 32 & 45 & 8 \\
\midrule
\multirow{2}{*}{Relations} & Parent or matte & 0 & 238 & 0 \\
 & Layer setting & 0 & 260 & 0 \\
\midrule
\multicolumn{2}{l}{Total} & 32,741 & 8,667 & 5,069 \\
\multicolumn{2}{l}{Total without path vertices and handles} & 677 & 5,239 & 353 \\
\multicolumn{2}{l}{Unknown defaults (not counted)} & 33 & 83 & 4 \\
\bottomrule
\end{tabular}}
\end{table}

\noindent\textbf{Mean Estimated Manual Operations (MEMO).}
MEMO counts the atomic operations in exported project JSON, using the same deconstruction script for all methods.
We sum the unit-weight operations in Table~\ref{tab:suppl_memo} per project and report their mean across cases in thousands.
Property changes are measured against defaults from the effect parameter library and a temporary shape layer. Properties with unknown defaults are excluded, as are names, labels, comments, composition settings, and easing edits. MEMO estimates structural authoring effort rather than clicks or editing time.

Table~\ref{tab:suppl_memo_example} breaks down the water-tornado projects in Fig.~\ref{fig:workflow_comparison}. Computer Use relies on dense vector paths, while Higgsfield MCP stacks geometric layers, adding paths, property changes, and relationships. Our project uses compact procedural controls, although dense texture paths still account for much of its MEMO score.

\subsection{User Study}
\label{sec:suppl_user_study}
The study ran as a web page, as shown in Fig.~\ref{fig:suppl_user_study}.
We give here the details that the main paper leaves out.
The 20 cases are shown to every participant in the same order, and the four candidates of a trial are rendered on the same black background at matched length.
The three criteria are answered separately, with the same video allowed for several of them, and the instructions define them so that overall quality excludes the match to the image and the prompt, image consistency covers subject, appearance, color, and style, and text consistency covers the content, attributes, and motion in the prompt.
A trial advances only after all three are answered, and earlier trials can be revised.

\subsection{VFX in Different Styles}
\label{sec:suppl_styles}
A procedural project does not commit to one rendering style, since the look of a VFX asset comes from the textures, shapes, and effects its components use rather than from a fixed generator.
Fig.~\ref{fig:suppl_styles} shows four benchmark flames in low-poly, anime, pixel-art, and magical styles. Each style is specified solely by the prompt and reference image, without changing the skills or model.
Every result remains an editable project, so a style can also be changed after generation by swapping the textures or effects of a component, in the same way as its color or shape.

\subsection{Ablation Studies}
\label{sec:suppl_ablation}
\label{sec:suppl_variants}
\begin{figure}[t]
\centering
\includegraphics[width=\linewidth]{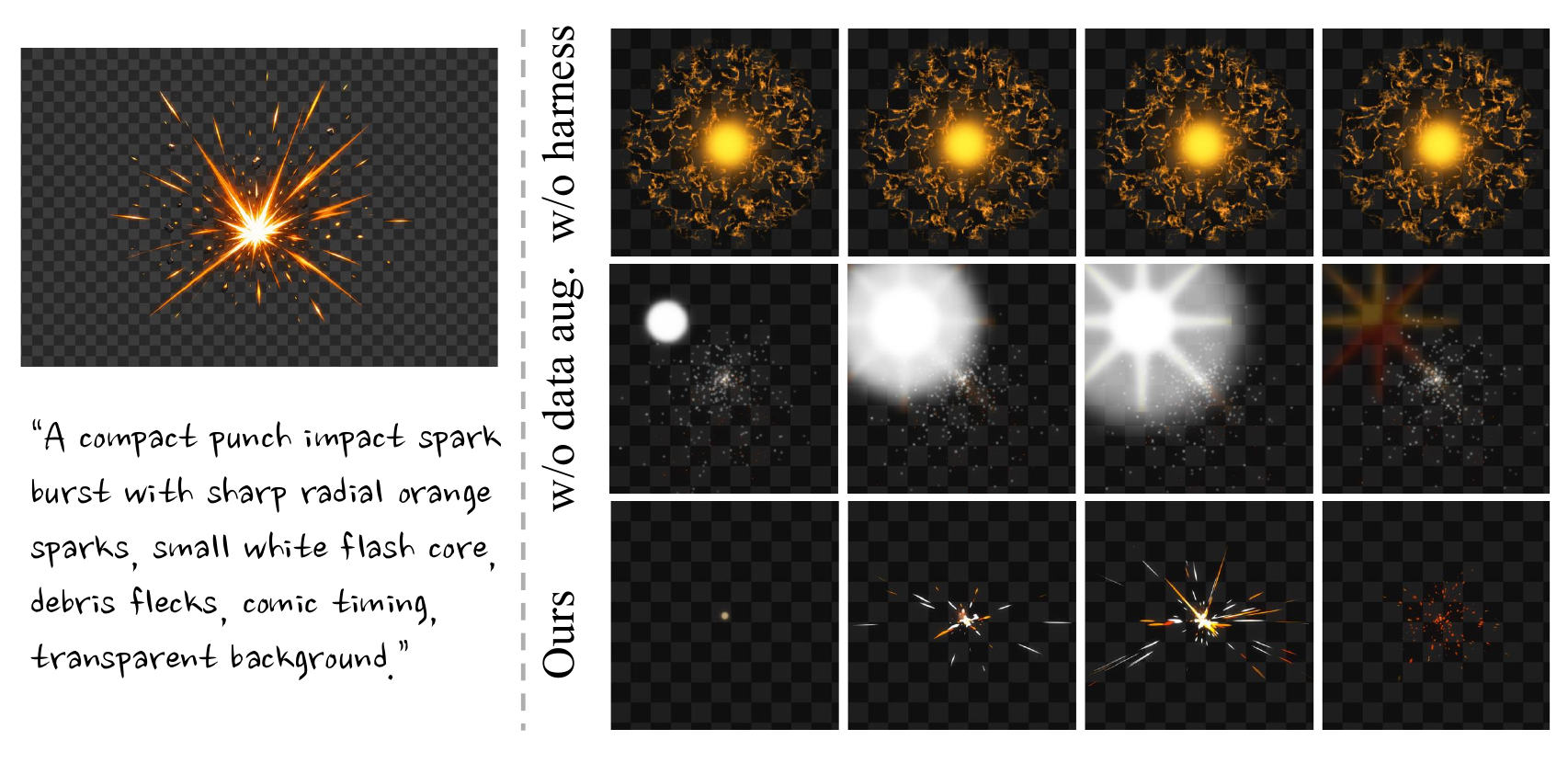}
\caption{Failure modes observed in Executor training ablations. The top row illustrates content unrelated to the request when harness context is removed. The middle row shows misaligned component centers without data cleaning and augmentation, denoted \emph{w/o data aug.} in the figure. The bottom row shows the full model's aligned, dispersing spark burst.}
\label{fig:ablation_executor}
\end{figure}

\begin{figure}[t]
\centering
\includegraphics[width=\linewidth]{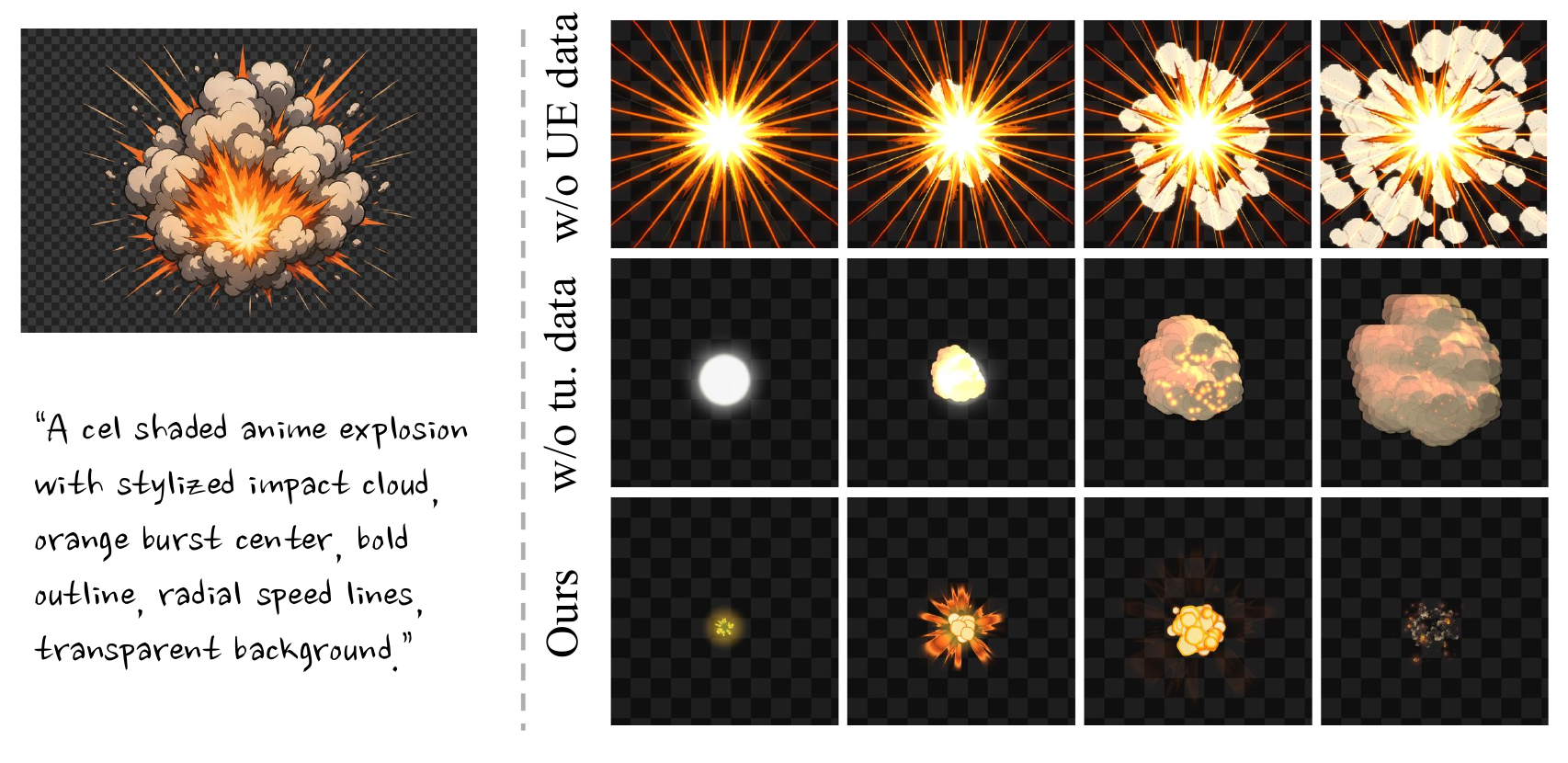}
\caption{Failure modes observed in Planner training ablations. Without UE data, the explosion flash in the top row is a stationary shape layer with only slight deformation. Without tutorial data, the model tends to reuse training compositions with limited adaptation, illustrated in the middle row by a result missing the requested explosion sparks. Training on all three data sources enables the full model to produce an expanding, dissipating burst in the bottom row.}
\label{fig:ablation_planner}
\end{figure}

\begin{figure}[t]
\centering
\includegraphics[width=\linewidth]{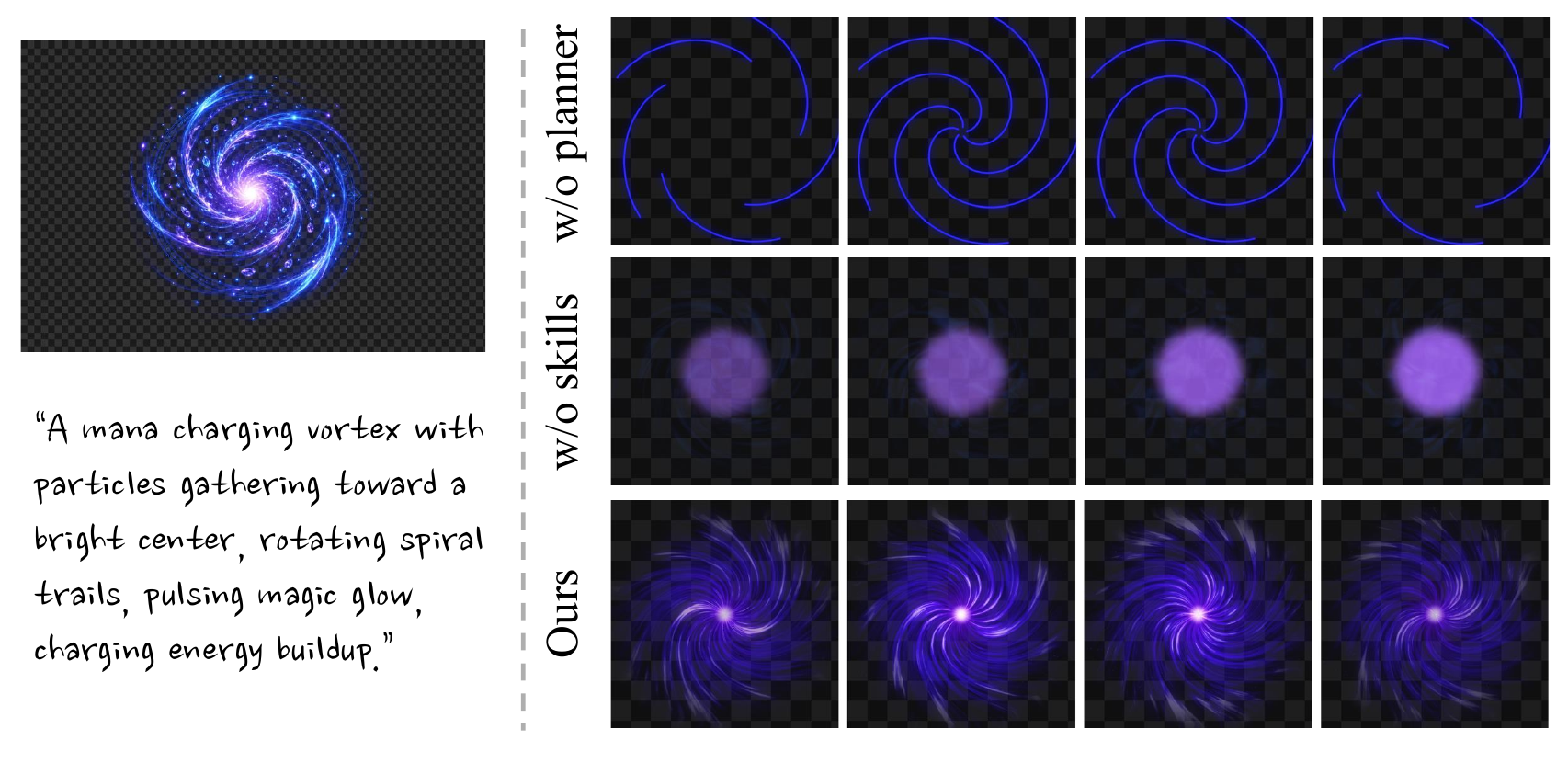}
\caption{Failure modes observed in inference ablations. Without the Planner, generation tends toward simple VFX constructed from shape layers, as illustrated by the spirals in the top row. Without effect knowledge retrieval, the model relies on a limited range of effects, producing the glow-dominated result in the middle row. The full pipeline produces distinct spiral trails around a bright core in the bottom row.}
\label{fig:ablation_inference}
\end{figure}

\noindent\textbf{Executor training.}
Both variants train the Executor for 200k updates while keeping the Planner fixed.
\emph{w/o harness} restricts the training context to the composition plan and previously generated project JSON, with the next composition JSON as the supervised output. It removes the surrounding agent-harness context while retaining data cleaning and augmentation. Without this context during training, the Executor often generates arbitrary content unrelated to the requested VFX despite receiving a composition plan. The top row of Fig.~\ref{fig:ablation_executor} illustrates this failure.
\emph{w/o cleaning \& augmentation} trains on the original, uncleaned projects without augmented variants. We remove these steps together because augmentation recombines building blocks from cleaned projects. The generated components often have misaligned centers. We attribute these offsets to training compositions with different resolutions and inconsistent center positions. Their coordinate systems are not standardized, so combining components learned from these projects can introduce spatial offsets, as illustrated in the middle row of Fig.~\ref{fig:ablation_executor}. Cleaning addresses this inconsistency by standardizing composition resolutions and centering effect anchor points. The full model produces an aligned, dispersing spark burst in the bottom row.

\noindent\textbf{Planner training.}
Both variants train the Planner for 200k updates while keeping the Executor fixed.
\emph{w/o UE data} trains the Planner on After Effects projects and tutorials, excluding Unreal Engine assets. The generated VFX occasionally contain stationary elements that do not follow the expected motion of the effect. In the top row of Fig.~\ref{fig:ablation_planner}, the explosion flash is a single stationary shape layer with only slight deformation, rather than an expanding burst.
\emph{w/o tutorial data} trains the Planner on After Effects projects and Unreal Engine assets, excluding tutorials. The model tends to reproduce compositions from the training data with little adaptation to the requested VFX. The middle row of Fig.~\ref{fig:ablation_planner} illustrates this limitation: the reused composition does not produce the sparks required by the explosion.
Our method combines all three data sources, helping it avoid nearly static VFX with only slight deformation and direct copying of training compositions.

\noindent\textbf{Inference.}
These variants use the fully trained models without retraining.
\emph{w/o planner} gives the Executor the reference image, text prompt, and skills, but no composition plan, and asks it to generate project JSON directly. Without explicit decomposition and composition guidance, the Executor tends to generate simple VFX that can be represented by shape layers. The simplified spirals in the top row of Fig.~\ref{fig:ablation_inference} illustrate this tendency.
\emph{w/o skills} disables effect knowledge retrieval by withholding effect parameter schemas and memory-bank entries. Without this guidance on how to use specialized effects, the model tends to rely on a narrow range of simpler effects, limiting the variety of components it composes. The glow-dominated result in the middle row of Fig.~\ref{fig:ablation_inference} illustrates this limitation. The full pipeline produces distinct spiral trails around a bright core in the bottom row.